\RequirePackage{fix-cm}
\documentclass[10pt,twocolumn,letterpaper]{article}
\usepackage[pagenumbers]{cvpr}
\usepackage[T1]{fontenc}
\usepackage{graphicx}
\usepackage{amsmath,amssymb}
\usepackage{booktabs}
\usepackage{array,multirow,tabularx}
\usepackage{xcolor}
\usepackage{colortbl}
\usepackage{enumitem}
\usepackage{microtype}
\definecolor{pendingcolor}{RGB}{130,70,5}
\providecolor{resultink}{RGB}{34,57,70}
\providecolor{resultmuted}{RGB}{95,108,116}
\providecolor{resultgap}{RGB}{145,90,26}

\graphicspath{{figures/}}

\usepackage{needspace}
\usepackage{fvextra}
\usepackage{tcolorbox}
\tcbuselibrary{breakable,skins}
\usepackage{longtable}
\usepackage{multicol}
\definecolor{cvprblue}{rgb}{0.21,0.49,0.74}
\usepackage[pagebackref,breaklinks,colorlinks,allcolors=cvprblue]{hyperref}
\title{RadTrace: Probing Medical Visual Reasoning Across Space and Time}
\newcommand{\radtraceauthors}{%
  \begin{minipage}[t]{.965\textwidth}
  \centering
  Benlu Wang\textsuperscript{1,2}, Junda Wang\textsuperscript{1}, Zhenyu Zhang\textsuperscript{3}, Jiaqing Yu\textsuperscript{4}, Shuo Han\textsuperscript{5}, Santhi Raj Kolamuri\textsuperscript{2}\\[1pt]
  Kanthi Raj Kolamuri\textsuperscript{6}, Juncheng Huang\textsuperscript{7}, Chin Siang Ong\textsuperscript{2}, Qin Qin\textsuperscript{8}, Chang Su\textsuperscript{9}\\[1pt]
  Wenqiu Cao\textsuperscript{10}, Xiangning Lin\textsuperscript{3}, Wuao Liu\textsuperscript{1}, Hong Yu\textsuperscript{11}, Zonghai Yao\textsuperscript{11}\par
  \vspace{4pt}
  {\small
  \mbox{\textsuperscript{1}University of Massachusetts Amherst}\quad \mbox{\textsuperscript{2}Yale University}\quad \mbox{\textsuperscript{3}Stanford University}\quad \mbox{\textsuperscript{4}Qingdao University}\\[1pt]
  \mbox{\textsuperscript{5}Mayo Clinic}\quad \mbox{\textsuperscript{6}Christian Medical College, Vellore}\quad \mbox{\textsuperscript{7}National University of Singapore}\quad \mbox{\textsuperscript{8}University of Illinois Urbana-Champaign}\\[1pt]
  \mbox{\textsuperscript{9}University at Buffalo, SUNY}\quad \mbox{\textsuperscript{10}University of Rhode Island}\quad \mbox{\textsuperscript{11}University of Massachusetts Lowell}\par}
  \end{minipage}%
}
\author{\radtraceauthors}
\makeatletter
\patchcmd{\@maketitle}{\vskip .375in}{\vskip .20in}{}{}
\patchcmd{\@maketitle}{\vspace*{24pt}}{\vspace*{12pt}}{}{}
\makeatother
\hypersetup{pdftitle={RadTrace: Probing Medical Visual Reasoning Across Space and Time},
  pdfauthor={Benlu Wang, Junda Wang, Zhenyu Zhang, Jiaqing Yu, Shuo Han, Santhi Raj Kolamuri, Kanthi Raj Kolamuri, Juncheng Huang, Chin Siang Ong, Qin Qin, Chang Su, Wenqiu Cao, Xiangning Lin, Wuao Liu, Hong Yu, Zonghai Yao}}
\begin{document}
\maketitle
\addtocontents{toc}{\protect\setcounter{tocdepth}{-1}}

\begin{abstract}
Humans' trust in radiological AI depends not only on correct diagnoses but also on accurate, consistent interpretation of supporting evidence.
A model can diagnose correctly yet contradict itself across answers about the same lesion, a failure hidden by diagnosis accuracy alone. 
Existing benchmarks assess diagnoses, spatial or temporal observations, and reasoning steps; less explored is whether independently elicited answers jointly provide a complete and consistent interpretation of a longitudinal case. 
We introduce RadTrace, a benchmark of 1,000 longitudinal cases that independently probes diagnosis and imaging interpretation. 
Complete-case accuracy (CCA) requires both the diagnosis and all requested details to be correct; a complementary audit checks evidence support and answer consistency. 
Leading models show substantial diagnosis--CCA gaps: 89.6\% vs. 56.4\% for GPT-6.1 Sol, 81.0\% vs. 25.3\% for Gemini 3.8 Flash, and 79.3\% vs. 38.1\% for Claude Opus 5.5. 
These gaps extend beyond omitted details: audited failures include incorrect anatomical attribution, reversed temporal changes, and incompatible claims across independently answered questions. 
Models also differ in how much they benefit from additional images: some improve case completeness, while others show only limited gains, indicating that greater access to evidence does not ensure its effective use.
These findings show diagnostic accuracy alone is insufficient to assess the reliability of image interpretation: whether models understand and use case evidence completely and consistently also matters for clinical trust.
\end{abstract}

\begin{figure}[t]
\centering
\includegraphics[width=0.96\columnwidth]{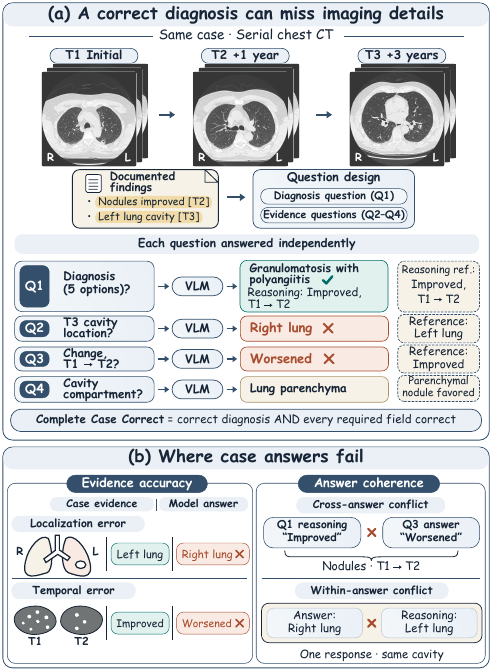}
\vspace{-1mm}
\caption{\textbf{A correct diagnosis can miss imaging details.} (a) A longitudinal case pairs diagnosis and independently answered interpretation questions. Constructed responses show a correct diagnosis alongside incorrect imaging observations. Original CT slices are unregistered across time. CT panels use slices from a case courtesy of \href{https://radiopaedia.org/cases/granulomatosis-with-polyangiitis-9}{Bruno Di Muzio, Radiopaedia.org, rID~75481}, arranged and labeled for this figure (\href{https://creativecommons.org/licenses/by-nc-sa/3.0/}{CC BY-NC-SA 3.0}). (b) Review checks anatomical and temporal claims against case evidence and examines cross-answer conflicts. The within-answer conflict illustrates the supplementary justification audit.}
\vspace{-3mm}
\label{fig:example}
\end{figure}

\section{Introduction}

Radiological interpretation connects observations across anatomy and time. A finding must be located relative to surrounding structures, matched to the relevant prior examination, and interpreted in terms of progression or treatment response~\cite{cho2026micxr,hu2023mimicdiff,ctspatialvqa2026,groundedct2025}. Reader studies show that explanation format can affect physician performance and reliance, while the effects of AI assistance vary across radiologists~\cite{prinster2024care,yu2024heterogeneity}. Physicians therefore need more than a correct disease name from a vision-language model: they need an account of the images that they can inspect and rely on. Consider a model that gives the right diagnosis but places the same lesion in different anatomical compartments when asked separate questions. Or it describes improvement in its diagnostic explanation, then reports worsening over the same interval in another answer. Such contradictions undermine the reliability of the interpretation and the grounds for clinical trust, even though the diagnostic choice remains correct.

Existing benchmarks capture important parts of this problem, but leave two connected challenges (Table~\ref{tab:benchmark-comparison}). Spatial and longitudinal benchmarks assess anatomical relationships and changes across examinations~\cite{cho2026micxr,hu2023mimicdiff,ctspatialvqa2026,groundedct2025}, while multi-image and structured-reasoning benchmarks connect observations to diagnoses~\cite{radreason2026,medcmr2026,yao2026medthinkvqa,zhou2025drvd}. First, success on these individual tasks does not establish that a model can supply all required evidence for the same case; diagnosis must be evaluated together with explicit spatial and temporal observations. Second, separately generated answers may be plausible individually yet incompatible together. Report evaluation and related-question methods examine errors and consistency~\cite{huang2024fineradscore,ostmeier2024green,selvaraju2020squint,tascon2023logical}, but a model's explanation, even when scored by an LLM judge, can omit details that an independent question would expose. A case-level evaluation must therefore test both completeness and agreement, comparing claims about the same finding and interval rather than mistaking genuine changes over time for contradictions.

We introduce RadTrace to address these challenges in 1,000 source-linked longitudinal radiology cases~\cite{radiopaedia}. Each case pairs a diagnostic question with imaging-interpretation questions, yielding 2,602 interpretation questions in total. Clinician-documented findings guide the questions and their source-linked references. As illustrated in Figure~\ref{fig:example}a, all questions are answered independently with the same case history, chronology, and images. This design tests whether the model can recover specified observations without inheriting its previous answers. We score each required detail and measure complete-case accuracy (CCA), which requires the diagnosis and all requested details to be correct. Figure~\ref{fig:example}b shows the complementary audit: claims are checked against documented evidence and compared across answers after aligning their anatomical and temporal context. Response quotations and supporting evidence make identified errors and conflicts inspectable. Together, these checks separate incomplete descriptions, incorrect observations, and incompatible accounts of a case.

Evaluation reveals a substantial gap between diagnosis and complete interpretation. GPT-6.1 Sol, Gemini 3.8 Flash, and Claude Opus 5.5 achieve diagnosis accuracies of 89.6\%, 81.0\%, and 79.3\%, but CCA falls to 56.4\%, 25.3\%, and 38.1\%, gaps of 33.2--55.7 percentage points. The drop is already apparent when the first follow-up is included (Table~\ref{tab:main-results}). Among eligible audited CCA failures with a correct diagnosis, cross-answer conflicts affect 10.6\% of Sol's answer sets and 70.5\% of Qwen3.8-27B's. Anatomical errors misassign findings to locations or compartments; longitudinal errors misinterpret changes across examinations. Thus, both evidence accuracy and agreement across independent answers can fail despite diagnostic success. Image-budget analysis adds a complementary finding: models benefit unevenly from additional images, with some improving completeness and others gaining little. Greater access to evidence does not uniformly translate into better interpretation.

\begin{table}[!t]
\centering
\begingroup
\definecolor{benchmarkYes}{RGB}{217,240,217}
\definecolor{benchmarkNo}{RGB}{242,242,242}
\definecolor{benchmarkSubset}{RGB}{255,242,212}
\sffamily
\fontsize{7.2}{8.5}\selectfont
\setlength{\tabcolsep}{1.7pt}
\setlength{\extrarowheight}{1.5pt}
\renewcommand{\arraystretch}{1.14}
\begin{tabularx}{\columnwidth}{
  >{\raggedright\arraybackslash}p{63.5pt}
  >{\raggedright\arraybackslash}p{27pt}
  >{\columncolor{benchmarkNo}\centering\arraybackslash}p{22.8pt}
  >{\raggedright\arraybackslash}p{56.8pt}
  >{\columncolor{benchmarkNo}\centering\arraybackslash}X}
\specialrule{1pt}{0pt}{0pt}
\textbf{Benchmark} & \textbf{Img.} &
\cellcolor{white}\textbf{Long.} & \textbf{Scored outputs} &
\cellcolor{white}\raggedright\arraybackslash\textbf{Cross-answer\newline conflict check} \\
\specialrule{.55pt}{.3pt}{.3pt}
Med-Diff-VQA~\cite{hu2023mimicdiff} &
2D & \cellcolor{benchmarkYes}Yes & Change QA & No \\
M3D-Bench~\cite{m3d2024} &
3D & No & QA, reports, localization & No \\
3D-RAD~\cite{gai2025rad} &
3D & No & Task-level QA & No \\
CT-SpatialVQA~\cite{ctspatialvqa2026} &
3D & No & Spatial QA & No \\
RadFM~\cite{radfm2023} &
3D-MM & No & QA, reports, rationales & No \\
DrVD-Bench~\cite{zhou2025drvd} &
2D & No & QA accuracy + report features & No \\
MI-CXR~\cite{cho2026micxr} &
2D & \cellcolor{benchmarkYes}Yes & Interval / trajectory reasoning & No \\
MedThinkVQA~\cite{yao2026medthinkvqa} &
2D-MM & \cellcolor{benchmarkSubset}Subset & Diagnosis + reasoning steps & No \\
RadM-Bench~\cite{wu2026radm} &
2D / 3D & No & Ranked diagnoses & No \\
\specialrule{.55pt}{.3pt}{.3pt}
\textbf{RadTrace} & \textbf{2D + 3D} & \cellcolor{benchmarkYes}\textbf{Yes} &
\textbf{Required fields\newline + complete-case\newline accuracy (CCA)} &
\cellcolor{benchmarkYes}\raggedright\arraybackslash
\textbf{Yes, across\newline independent\newline answers} \\
\specialrule{1pt}{0pt}{0pt}
\end{tabularx}
\endgroup
\captionsetup{font={footnotesize,sf}}
\caption{Comparison of representative medical imaging benchmarks by image evidence, longitudinal input, and evaluation focus. RadTrace combines 2D and 3D evidence within each case, scores required fields and case completeness (a correct diagnosis and all required evidence fields), and checks contradictions across independent answers about the same case. Img. = image evidence; Long. = longitudinal image input; MM = multiple imaging modalities; QA = question answers. \textquotedblleft+\textquotedblright{} indicates combined evidence and \textquotedblleft/\textquotedblright{} alternative inputs. No denotes a feature not included in the benchmark protocol; Subset denotes inclusion in part of the dataset.}
\vspace{-3mm}
\label{tab:benchmark-comparison}
\end{table}

Our contributions are threefold:
\begin{itemize}
\item A longitudinal case benchmark: RadTrace pairs diagnosis with independent questions about anatomical findings and their evolution, grounded in 1,000 source-linked cases and 2,602 interpretation questions.
\item A completeness-and-consistency evaluation: required-detail scoring and CCA measure whether the full requested account is correct, while an anatomically and temporally aligned audit identifies unsupported or incompatible claims with traceable evidence.
\item An empirical account of reliability gaps: we distinguish incomplete evidence from spatial errors, longitudinal errors, and cross-answer conflicts, and examine model-dependent benefits from additional images. These analyses expose what a correct diagnosis leaves unresolved when physicians assess whether to trust a model's interpretation.
\end{itemize}

\section{Related Work}
\label{sec:related}

\paragraph{Spatial and temporal understanding in radiology}
VQA-RAD introduced clinician-authored questions and reference answers about radiology images~\cite{lau2018vqarad}. Radiological reasoning connects anatomical findings across slices, views, and examinations. RadFM~\cite{radfm2023} and M3D~\cite{m3d2024} establish broad 2D/3D frameworks, while RadGenome-ChestCT~\cite{groundedct2025} and CT-SpatialVQA~\cite{ctspatialvqa2026} make regional grounding and structural relationships explicit evaluation targets. Multi-image benchmarks connect these observations at a broader scale: MedThinkVQA~\cite{yao2026medthinkvqa} integrates per-image findings into summaries and diagnoses, including longitudinal follow-up cases, and MedFrameQA~\cite{medframeqa2026} links medical video frames through diagnostic narratives. For temporal interpretation, Medical-Diff-VQA~\cite{hu2023mimicdiff} compares current and prior chest radiographs, MI-CXR~\cite{cho2026micxr} evaluates changes across five chronologically ordered examinations, and 3D-RAD~\cite{gai2025rad} combines current CT with historical disease-presence labels. RadTrace connects spatial correspondence and temporal interpretation within a shared longitudinal case. Current and relevant prior images support questions about the identity, relationships, and evolution of findings. Independently elicited answers then make it possible to examine whether the same anatomical finding and interval are described accurately and compatibly across questions, linking local observations to a coherent account of the case.

\paragraph{Structured reasoning and visual evidence evaluation}
Structured evaluation makes the observations and judgments underlying a diagnosis explicit. DrVD-Bench~\cite{zhou2025drvd} and Med-CMR~\cite{medcmr2026} decompose diagnosis into visual and clinical tasks; RadRBench-CXR~\cite{radreason2026}, CORTEX~\cite{cortex2026}, and DeepTumorVQA~\cite{deeptumorvqa2026} evaluate support, completeness, or stage-specific reasoning, including intermediate tool actions in DeepTumorVQA. VQA v2 uses complementary images to probe dependence on language priors~\cite{goyal2017making}. MedQA-MM~\cite{wang2026medqamm} uses modality ablations and matched repairs to probe shortcuts through text, answer options, and image annotations, while MedGemma 1.5~\cite{sellergren2026medgemma15} evaluates sampled volumetric inputs alongside anatomical localization and longitudinal chest X-ray interpretation. RadTrace combines structured evidence requirements with controlled variation in image availability. Source-linked Radiopaedia cases~\cite{radiopaedia} and text-only screening anchor the task design; independent diagnosis and interpretation answers expose the model's judgments without feeding earlier answers forward. Field scores measure individual requirements, CCA measures whether diagnosis and all required evidence succeed together, and image-budget experiments test how evidence answers respond to additional visual input. This combination separates access to evidence from the completeness of its interpretation.

\paragraph{Answer consistency and claim-level auditing}
Related-question evaluation and report auditing examine whether a model's statements are accurate and mutually compatible. ConVQA~\cite{ray2019convqa}, SQuINT~\cite{selvaraju2020squint}, and Logical Implications for VQA Consistency~\cite{tascon2023logical} assess relations among answers to connected questions, while ProbMed~\cite{yan2025probmed} pairs factual medical questions with adversarial versions containing negated or hallucinated attributes. In report evaluation, RadGraph F1 measures clinical entity--relation overlap, while RadCliQ combines metrics to predict radiologist-assessed errors~\cite{yu2023radcliq}. GREEN~\cite{ostmeier2024green} and FineRadScore~\cite{huang2024fineradscore} locate clinically meaningful discrepancies and propose error categories or line-level corrections; RADAR~\cite{sun2026radar} and MedErr-CT~\cite{mederrct2025} evaluate image-supported report review and controlled error correction. Beyond Answer Accuracy~\cite{beyondansweraccuracy2026} adds claim-level support labels and citations to retrieval-augmented chest X-ray VQA.
RadTrace brings diagnostic explanations and independent evidence answers into one longitudinal review unit. Its audit aligns claims by anatomical entity, examination or interval, attribute, and relevant conditions before comparing them: a finding can shrink in one interval and grow in another without conflict. Response quotations and source evidence make individual findings inspectable, while required-field scoring provides the complementary measure of correctness and completeness. Together, these evaluations distinguish unmet requirements, inaccurate observations, and incompatible descriptions across a case.

\section{RadTrace Data Construction}
\label{sec:dataset}

\begin{figure}[!ht]
\centering
\includegraphics[width=82mm]{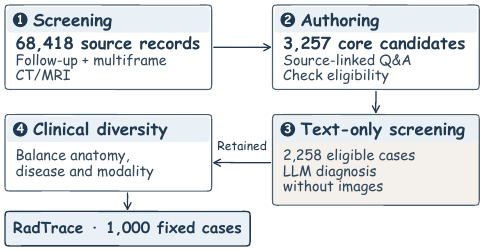}
\caption{\textbf{RadTrace construction.} Source screening, question authoring, text-only filtering, and diversity balancing yield the fixed 1,000-case cohort.}
\label{fig:dataset-construction}
\end{figure}

RadTrace pairs one diagnostic question with two to five imaging interpretation questions, called follow-ups, in each of 1,000 radiology cases (Figure~\ref{fig:dataset-construction}). Models answer the questions independently.

\begin{figure*}[t]
\centering
\includegraphics[width=\textwidth]{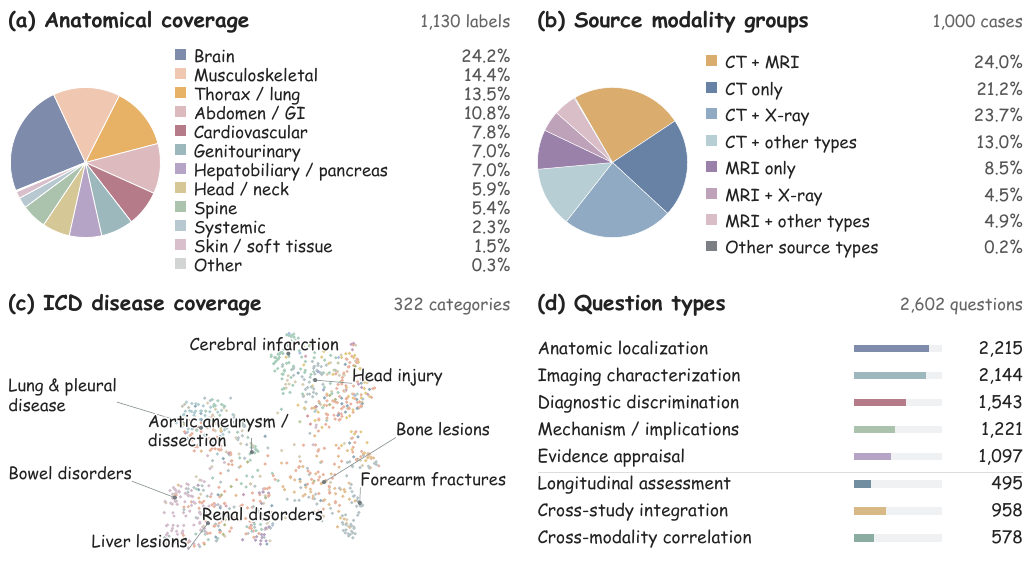}
\caption{\textbf{Dataset composition and coverage.} (a) Shares of 1,130 anatomical label assignments. (b) Cases grouped by source-study modality and image type. (c) Source-text map colored by primary ICD chapter. (d) Counts across eight overlapping AI-annotated types for the 2,602 interpretation questions.}
\label{fig:dataset-coverage}
\end{figure*}

\begin{figure*}[t]
\centering
\includegraphics[width=\textwidth]{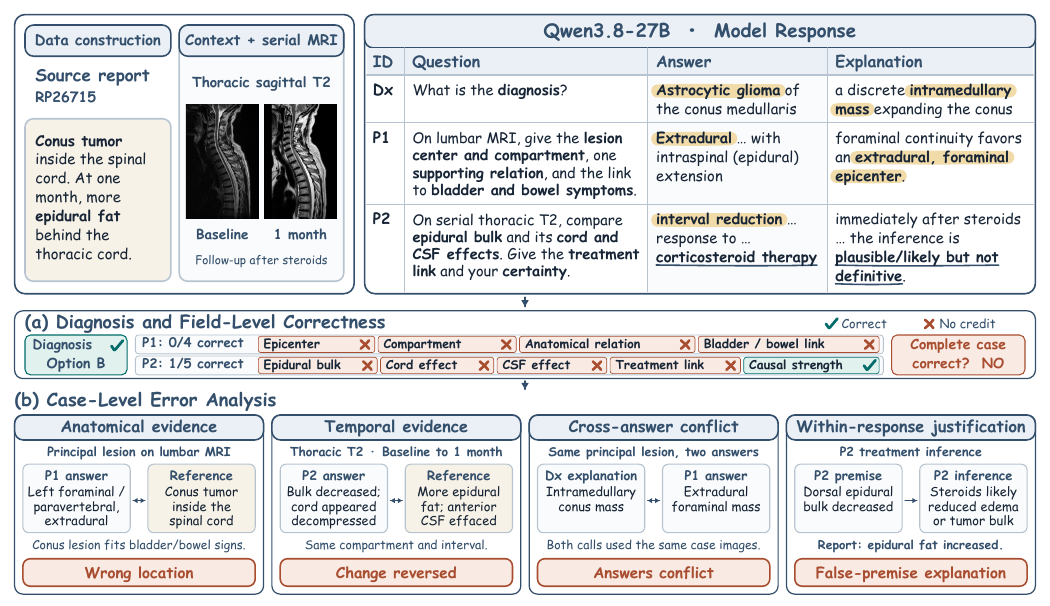}
\vspace{-7mm}
\caption{\textbf{Correct diagnosis with both follow-up answers incorrect.} Qwen3.8-27B selects the correct diagnosis for \href{https://radiopaedia.org/cases/spinal-cord-glioblastoma}{RP26715}. (a) The follow-up answers earn credit for 0/4 and 1/5 required fields. (b) The audit identifies a tumor localization error, a reversed interval change, and a cross-answer conflict between intramedullary and extradural descriptions of the same lesion. The treatment explanation uses a false premise, illustrating a separate within-response justification failure. Questions are condensed and responses excerpted.}
\vspace{-3mm}
\label{fig:evaluation-protocol}
\end{figure*}

\subsection{Source cases and evidence questions}
We screened 68,418 Radiopaedia records to identify 3,257 core candidates for question authoring (Appendix~A). Radiopaedia cases undergo editorial peer review~\cite{radiopaedia}. We selected cases with at least two clinically distinct, image-backed examinations or procedural states from the same patient and at least one anatomical multiframe CT or MRI series.

\paragraph{Question and reference construction.}
GPT-6.1 Sol~\cite{openai2026gpt61sol} first generates five answer options based on the source-reported diagnosis. It then drafts the diagnosis question, follow-ups, and provisional reference answers from clinician-documented findings, clinical context, and source images. A text-only step defines separate fields for the requested observations, relationships, and interpretations, preserving acceptable alternatives and uncertainty. In the serial spine MRI case in Figure~\ref{fig:evaluation-protocol}a, the second follow-up (P2) uses three fields for the interval change in epidural tissue and its effects on the spinal cord and cerebrospinal fluid space. Two more fields ask how the change relates to treatment and how certain that link is. This separation lets us score the observations and the clinical interpretation individually.

\paragraph{Source links and physician review.} Each question and reference answer retains its source-case ID. Reference annotations store image indices and the location and exact wording of source quotations for individual answer components when available. Automated checks verify question IDs, the links between fields and reference components, and the quotations against the archived text. These links let a reviewer trace a scored field back to the source evidence. All 2,602 interpretation references point to source images, and 2,556 (98.2\%) include a verbatim quotation. We keep source titles, discussions, and reference answers separate from model inputs. Physicians rated 306 of 309 reviewed questions as medically correct (99.0\%, Appendix~B). Appendix~A details authoring and source checks.

\subsection{Cohort selection}
We used LLMs to screen 2,258 eligible cases by answering the diagnosis question from text alone. We selected 1,000 cases from the retained pool to cover a range of anatomical regions, diseases, and imaging modalities. All reported evaluations use this fixed cohort (Appendix~A).

\subsection{Dataset composition and coverage}
RadTrace contains 3,602 questions, including 1,000 diagnosis questions and 2,602 interpretation questions with 10,705 required answer fields. Source-derived primary diagnoses span 322 ICD-10 categories across 20 chapters. Figure~\ref{fig:dataset-coverage} summarizes coverage, with detailed distributions in Appendix~A.

\section{Experimental Setup}
\label{sec:setup}
\label{sec:protocol}
\label{sec:experiment}

\subsection{Independent question answering}
We evaluate 33 configurations on the fixed 1,000-case cohort. Figure~\ref{fig:main-results-overview} presents diagnosis and CCA for 29 general-purpose and medical-domain models, including the GPT~\cite{openai2026gpt61sol,openai2026gpt61terra,openai2026gpt6luna}, Claude~\cite{anthropic2026opus55,anthropic2026sonnet55,anthropic2026haiku55}, Gemini~\cite{deepmind2026gemini38flash}, and Muse Spark~\cite{meta2026musespark13} families. Appendix~B records the model sources, and Appendix~C gives the full comparison. We query the model separately for each question. Each call receives that question, the shared clinical history and recorded timing, and the selected images with their source indices and acquisition metadata (Figure~\ref{fig:example}a).

We cap the main comparison at 85 source images per case, taking MedGemma 1.5's limit of 85 axial slices per volumetric CT or MRI query as a precedent~\cite{sellergren2026medgemma15}. A common cap helps manage input length and inference cost across general-purpose and medical models. The source cases contain a mean of 470.3 images (median 327), and 126 of 1,000 cases (12.6\%) fall within the cap. The selected inputs average 80.6 images per case. Appendices~A and B detail sampling and input counts.

\subsection{Correctness and completeness of final answers}
We match the diagnosis to the reference choice. DeepSeek-V4.1-Flash-1017~\cite{deepseek2026flash1017} scores the fields extracted from each final answer. It uses the question, reference answers with their accepted uncertainty, and grading instructions for the requested fields (Figure~\ref{fig:evaluation-protocol}a). All scheduled cases and fields count towards the scores. Failed requests and missing or invalid answers receive zero credit (Appendices~B and E). The grader agreed with the physicians on 602 of 649 ratings of individual required fields (92.8\%; Appendix~B).

Field accuracy is the share of the 10,705 required fields answered correctly. Whole-question accuracy requires every field in a question to be correct. Complete-case accuracy (CCA) is the share of cases with a correct diagnosis and full credit on every required field. Table~\ref{tab:main-results} adds follow-ups to the diagnosis in a fixed order on the same 1,000 cases.

\subsection{Consistency and case-level error analysis}
GPT-6.1 Sol reviews each model's diagnosis and follow-up answers together in a text-only audit (Figure~\ref{fig:evaluation-protocol}b). It checks the answers and visible explanations against the questions, reference answers, case text, and acquisition metadata, with model identities masked. The audit covers 13 configurations, including six closed-source (GPT, Claude, Gemini, and Muse Spark), six general-purpose open-weight (DeepSeek and Qwen), and one medical-domain open-weight (HuatuoGPT-3-27B). Table~\ref{tab:diagnosis-comparison} summarizes 10,213 eligible CCA-failing answer sets, using the same per-model set for its three focal categories.

Spatial errors concern location, anatomical identity, or relationships between structures. Longitudinal errors (E5) concern what changes or stays stable across examinations. Cross-answer conflicts (C1) are incompatible claims in independently generated answers about the same finding, examination or interval, attribute, and relevant clinical conditions. The supplementary audit also reports within-response justification failures (C2), including internal contradictions and explanations based on false premises. Appendices~B, C, and D give the definitions, results, and examples, respectively.

\subsection{Input comparisons and sensitivity analyses}
We vary the image budget from text only to 85 images per case. Figure~\ref{fig:random-image-repeats} traces diagnostic accuracy and CCA for five models across the tested budgets. CCA combines diagnosis and follow-up answers generated at the same image budget. Appendix~B details the sampling protocol. The 3D input experiments appear in Appendix~C.

\section{Results}
\label{sec:results}

\begin{figure}[!t]
\centering
\includegraphics[width=\columnwidth]{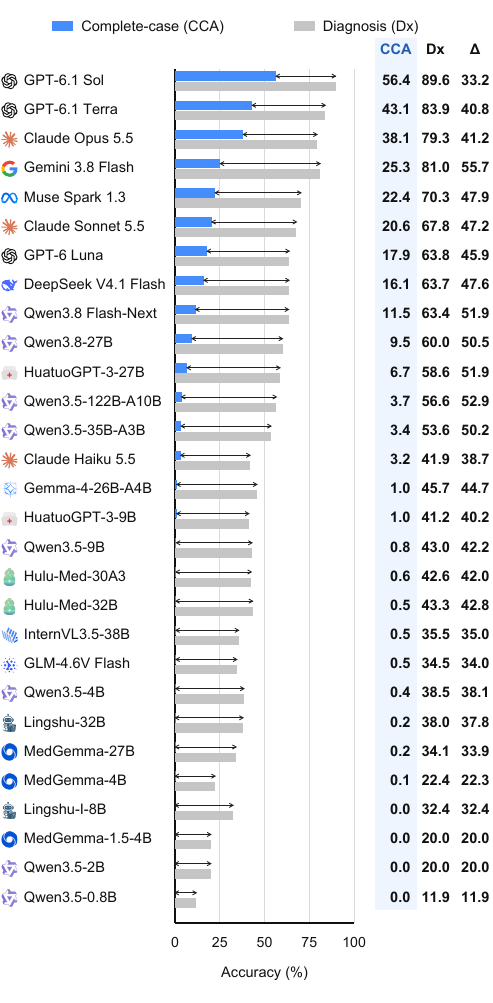}
\vspace{-7mm}
\caption{\textbf{Complete-case accuracy and diagnosis for 29 models.} CCA is the share of cases with a correct diagnosis and all required follow-up fields correct. Both metrics use the same 1,000 cases. $\Delta$ is Dx minus CCA in percentage points. All 33 configurations appear in Appendix~C.}
\vspace{-3mm}
\label{fig:main-results-overview}
\end{figure}

\subsection{Diagnostic success exceeds complete case interpretation}
Diagnostic accuracy and CCA rank models differently (Figure~\ref{fig:main-results-overview}). Gemini 3.8 Flash leads Claude Opus 5.5 on diagnosis (81.0\% vs.\ 79.3\%). Opus leads on CCA (38.1\% vs.\ 25.3\%). The five general-purpose open-weight configurations with the highest diagnostic accuracy score 53.6--63.7\% on diagnosis and 3.4--16.1\% on CCA. The gap spans 47.6--52.9 percentage points across these five configurations.

Table~\ref{tab:main-results} shows how early the gap appears. Sol scores 89.6\% on diagnosis, 70.9\% with the first follow-up, 60.7\% with the first two, and 56.4\% for the complete case. The corresponding scores for Qwen3.8-27B are 60.0\%, 23.4\%, 12.0\%, and 9.5\%. For both models, the first follow-up accounts for the largest drop. A single question that requires a specific observation or interpretation thus exposes much of the gap.

Appendix~C scores the interpretation answers on their own. Opus answers every required field correctly in 46.7\% of cases and Gemini in 29.9\%. The diagnosis--CCA gap changes by less than three percentage points for each of 21 configurations on the 597 cases whose reference components all have verbatim citations and direct or partial support labels (Appendix~C). Appendix~C breaks down Sol's 332 correctly diagnosed cases that fall short of CCA. About half contain only correct or partially correct fields. The rest contain at least one incorrect or missing field.

\begin{table}[t]
\caption{\textbf{Cumulative case accuracy (\%).} All columns use 1,000 cases. +$k$ requires correct diagnosis (Dx) and all fields through follow-up $k$, or all available follow-ups if fewer exist. CCA requires correct diagnosis and all follow-up fields correct. Rows include all configurations with CCA $\geq 5\%$ and two medical baselines; bold marks column maxima. F: Flash. All 33 configurations appear in Appendix~C.}
\label{tab:main-results}
\centering
\begingroup
\definecolor{mtink}{RGB}{30,65,83}
\definecolor{mtcca}{HTML}{EFF5FF}
\definecolor{mtccaheader}{HTML}{245DB0}
\definecolor{mtband}{RGB}{242,246,248}
\definecolor{mtseparator}{RGB}{222,228,231}
\fontsize{8.5}{10.7}\selectfont
\setlength{\tabcolsep}{1.1pt}
\renewcommand{\arraystretch}{1.00}
\setlength{\aboverulesep}{2pt}
\setlength{\belowrulesep}{2pt}
\begin{tabular}{@{}p{47pt}p{54pt}*{5}{>{\raggedleft\arraybackslash}p{19.5pt}}>{\columncolor{mtcca}[\tabcolsep][1pt]\raggedleft\arraybackslash}p{22pt}@{\hspace{1pt}}}
\toprule
\textbf{Family} & \textbf{Variant} & \textbf{Dx} & \textbf{+1} & \textbf{+2} & \textbf{+3} & \textbf{+4} & \textcolor{mtccaheader}{\textbf{CCA}} \\
\midrule
\rowcolor{mtband}[0pt][0pt]
\multicolumn{8}{@{}l@{}}{\textcolor{mtink}{\textbf{Closed-source}}} \\
\addlinespace[2pt]
\multirow[t]{3}{*}{\textbf{GPT}} & 6.1-Sol & \textbf{89.6} & \textbf{70.9} & \textbf{60.7} & \textbf{56.8} & \textbf{56.4} & \textbf{56.4} \\
 & 6.1-Terra & 83.9 & 61.9 & 48.3 & 43.5 & 43.1 & 43.1 \\
 & 6-Luna & 63.8 & 34.7 & 22.7 & 18.3 & 17.9 & 17.9 \\
\arrayrulecolor{mtseparator}
\specialrule{0.25pt}{1.75pt}{1.75pt}
\arrayrulecolor{black}
\multirow[t]{2}{*}{\textbf{Claude}} & Opus 5.5 & 79.3 & 57.7 & 43.0 & 38.3 & 38.1 & 38.1 \\
 & Sonnet 5.5 & 67.8 & 37.0 & 23.8 & 20.8 & 20.6 & 20.6 \\
\arrayrulecolor{mtseparator}
\specialrule{0.25pt}{1.75pt}{1.75pt}
\arrayrulecolor{black}
\textbf{Gemini} & 3.8 Flash & 81.0 & 50.4 & 31.7 & 25.5 & 25.3 & 25.3 \\
\arrayrulecolor{mtseparator}
\specialrule{0.25pt}{1.75pt}{1.75pt}
\arrayrulecolor{black}
\textbf{Meta Muse} & Spark 1.3 & 70.3 & 42.6 & 26.9 & 22.7 & 22.4 & 22.4 \\
\addlinespace[3pt]
\rowcolor{mtband}[0pt][0pt]
\multicolumn{8}{@{}l@{}}{\textcolor{mtink}{\textbf{General-purpose open-weight}}} \\
\addlinespace[2pt]
\textbf{DeepSeek} & V4.1 F-1017 & 63.7 & 35.6 & 21.0 & 16.3 & 16.1 & 16.1 \\
\arrayrulecolor{mtseparator}
\specialrule{0.25pt}{1.75pt}{1.75pt}
\arrayrulecolor{black}
\multirow[t]{2}{*}{\textbf{Qwen}} & 3.8 F-Next & 63.4 & 31.1 & 14.7 & 11.9 & 11.5 & 11.5 \\
 & 3.8-27B & 60.0 & 23.4 & 12.0 & 9.5 & 9.5 & 9.5 \\
\addlinespace[3pt]
\rowcolor{mtband}[0pt][0pt]
\multicolumn{8}{@{}l@{}}{\textcolor{mtink}{\textbf{Medical-domain}}} \\
\addlinespace[2pt]
\textbf{HuatuoGPT} & 3-27B & 58.6 & 20.5 & 9.9 & 6.9 & 6.7 & 6.7 \\
\arrayrulecolor{mtseparator}
\specialrule{0.25pt}{1.75pt}{1.75pt}
\arrayrulecolor{black}
\textbf{Hulu-Med} & 30A3 & 42.6 & 4.6 & 0.7 & 0.6 & 0.6 & 0.6 \\
\arrayrulecolor{mtseparator}
\specialrule{0.25pt}{1.75pt}{1.75pt}
\arrayrulecolor{black}
\textbf{MedGemma} & 27B & 34.1 & 3.2 & 0.4 & 0.2 & 0.2 & 0.2 \\
\bottomrule
\end{tabular}
\endgroup
\end{table}

\subsection{Spatial and temporal judgments remain difficult}
Among audited CCA failures, the balance of spatial and longitudinal errors varies across models (Table~\ref{tab:diagnosis-comparison}). GPT-6.1 Sol shows more spatial than longitudinal errors (22.6\% vs.\ 4.4\%). For Gemini 3.8 Flash, longitudinal errors are more frequent (38.3\% vs.\ 29.6\% spatial). Qwen3.8-27B has high rates in both categories (57.0\% spatial and 50.7\% longitudinal).

In correctly diagnosed cases with a spatial error, localization or anatomical identity errors appear in 82.4\% of Sol's answer sets and 85.3\% of Qwen3.8-27B's (Appendix~C). The cases in Appendix~D show how a correct diagnosis can coexist with a misread finding. Sol identifies semilobar holoprosencephaly and reports an anterior callosal remnant. The MRI record documents preserved posterior callosal tissue and absent anterior structures. GPT-6 Luna identifies postoperative pelvic adhesions and reports posterior uterine displacement over four months, although the record describes a stable uterine position over that interval. The two cases illustrate judgments beyond the diagnostic choice, namely identifying which part of a structure is preserved and determining whether a finding changes between examinations.

\subsection{Correct diagnoses can coexist with cross-answer conflicts}
Among eligible audited CCA failures with a correct diagnosis, cross-answer conflicts occur in 35/329 (10.6\%) of Sol's answer sets and 347/492 (70.5\%) of Qwen3.8-27B's (Appendix~C). These conflicts reveal incompatible descriptions of the same finding even when the diagnostic choice is correct.

A separate comparison uses 239 cases selected as joint-scoring failures in all seven original configurations, with all eight audit categories available for each configuration. Cross-answer conflicts occur in 36/239 (15.1\%) of Sol's answer sets and 175/239 (73.2\%) of Qwen3.8-27B's (Appendix~C). The model difference thus persists when case membership is held fixed.

Figure~\ref{fig:evaluation-protocol} shows the conflicting claims. Qwen gives the correct diagnosis and describes an intramedullary mass expanding the conus in its diagnostic explanation. Its independently generated first follow-up places the same principal lesion in an extradural foraminal compartment. The two locations cannot both describe that lesion. Field scoring flags the incorrect compartment, and the aligned audit additionally identifies the conflict between the two answers. In Appendix~D, Sol correctly identifies a left temporal cavernous malformation but places it on the right in a follow-up about the same preoperative MRI, illustrating the same failure for laterality.

The second follow-up in Figure~\ref{fig:evaluation-protocol} illustrates a separate within-response justification failure. Qwen takes a decrease in epidural tissue from baseline to one month as evidence of a response to corticosteroids. The case record shows that epidural fat increased over the same interval. The treatment explanation therefore rests on a false premise, a C2 finding reported in the supplementary audit.

\begin{table}[t]
\caption{\textbf{Evidence errors and cross-answer conflicts.}
For each model, percentages use the same eligible audited CCA-failing answer sets. Categories overlap. Cross-answer conflicts are C1 findings.
Appendix~C gives the full audit breakdown.}
\label{tab:diagnosis-comparison}
\centering
\begingroup
\definecolor{audink}{RGB}{29,60,77}
\definecolor{audteal}{RGB}{39,112,116}
\definecolor{audblue}{RGB}{71,92,139}
\definecolor{audtrack}{RGB}{233,237,239}
\definecolor{audtick}{RGB}{195,205,208}
\definecolor{audband}{RGB}{241,245,246}
\fontsize{8.3}{9.55}\selectfont
\setlength{\unitlength}{0.195pt}
\setlength{\tabcolsep}{2pt}
\setlength{\aboverulesep}{1.5pt}
\setlength{\belowrulesep}{1.5pt}
\renewcommand{\arraystretch}{1.13}
\newcommand{\auditstrip}[2]{%
  \begin{picture}(100,21)
    \put(0,10){\color{audtrack}\rule{100\unitlength}{1.5pt}}
    \put(50,7){\color{audtick}\rule{0.25pt}{2.7pt}}
    \put(0,10){\color{#2}\rule{#1\unitlength}{1.5pt}}
  \end{picture}%
  \hspace{2.5pt}\makebox[15pt][r]{\textcolor{audink}{#1}}%
}
\begin{tabular*}{\columnwidth}{@{}l@{\extracolsep{\fill}}ccc@{}}
\toprule
\textbf{Model}
 & \textcolor{audteal}{\textbf{Spatial}}
 & \textcolor{audteal}{\textbf{Longitudinal}}
 & \textcolor{audblue}{\shortstack{\textbf{Cross-answer}\\\textbf{conflicts}}} \\
\midrule
\rowcolor{audband}[0pt][0pt] \multicolumn{4}{@{}l@{}}{\textbf{Closed-source}} \\
\textbf{GPT-6.1} Sol & \auditstrip{22.6}{audteal} & \auditstrip{4.4}{audteal} & \auditstrip{14.4}{audblue} \\
\textbf{GPT-6.1} Terra & \auditstrip{18.5}{audteal} & \auditstrip{6.3}{audteal} & \auditstrip{9.0}{audblue} \\
\textbf{GPT-6} Luna & \auditstrip{34.8}{audteal} & \auditstrip{11.6}{audteal} & \auditstrip{24.0}{audblue} \\
\textbf{Claude} Opus 5.5 & \auditstrip{32.9}{audteal} & \auditstrip{22.9}{audteal} & \auditstrip{38.8}{audblue} \\
\textbf{Gemini} 3.8 Flash & \auditstrip{29.6}{audteal} & \auditstrip{38.3}{audteal} & \auditstrip{32.2}{audblue} \\
\textbf{Muse Spark} 1.3 & \auditstrip{38.3}{audteal} & \auditstrip{37.4}{audteal} & \auditstrip{50.3}{audblue} \\
\addlinespace[3.5pt]
\rowcolor{audband}[0pt][0pt] \multicolumn{4}{@{}l@{}}{\textbf{General-purpose open-weight}} \\
\textbf{DeepSeek} V4.1 Flash-1017 & \auditstrip{42.0}{audteal} & \auditstrip{23.2}{audteal} & \auditstrip{31.4}{audblue} \\
\textbf{Qwen3.8} Flash-Next & \auditstrip{49.3}{audteal} & \auditstrip{50.2}{audteal} & \auditstrip{69.0}{audblue} \\
\textbf{Qwen3.8}-27B & \auditstrip{57.0}{audteal} & \auditstrip{50.7}{audteal} & \auditstrip{74.7}{audblue} \\
\textbf{Qwen3.5}-35B-A3B & \auditstrip{54.7}{audteal} & \auditstrip{47.4}{audteal} & \auditstrip{57.8}{audblue} \\
\textbf{Qwen3.5}-9B & \auditstrip{59.6}{audteal} & \auditstrip{49.9}{audteal} & \auditstrip{60.7}{audblue} \\
\textbf{Qwen3.5}-4B & \auditstrip{60.0}{audteal} & \auditstrip{55.8}{audteal} & \auditstrip{58.3}{audblue} \\
\addlinespace[3.5pt]
\rowcolor{audband}[0pt][0pt] \multicolumn{4}{@{}l@{}}{\textbf{Medical-domain open-weight}} \\
\textbf{HuatuoGPT}-3-27B & \auditstrip{53.5}{audteal} & \auditstrip{47.1}{audteal} & \auditstrip{65.2}{audblue} \\
\bottomrule
\end{tabular*}
\endgroup
\end{table}
\subsection{Image budget and case interpretation}
\begin{figure}[t]
\centering
\includegraphics[width=\columnwidth]{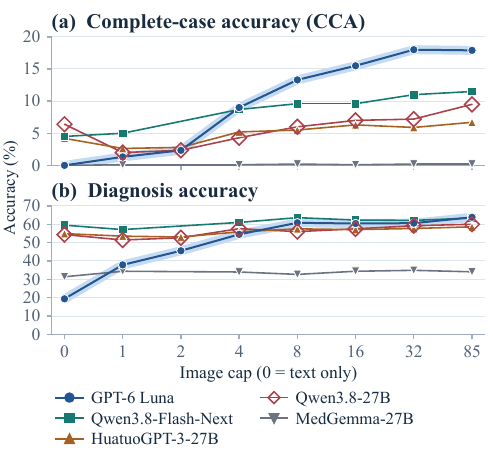}
\caption{\textbf{Complete-case and diagnostic accuracy by image budget.} At each of the 1- and 2-image budgets, points for GPT-6 Luna, Qwen3.8-27B, and HuatuoGPT-3-27B average ten runs with randomly sampled images. Other points come from single runs.}
\label{fig:random-image-repeats}\vspace{-12pt}
\end{figure}

One image can lower complete-case accuracy (Figure~\ref{fig:random-image-repeats}). Across ten random draws, one-image CCA averages 1.99\% for Qwen3.8-27B and 2.63\% for HuatuoGPT-3-27B, down from 6.40\% and 4.20\% with text alone. Both surpass their text-only CCA at higher budgets. HuatuoGPT-3-27B reaches 5.2\% with four images, and Qwen3.8-27B reaches 7.2\% with 32 images.

Luna responds differently to the first image. Mean diagnostic accuracy rises to 37.87\% and mean CCA to 1.32\%, from 19.4\% and 0.0\% with text alone. From 8 to 32 images, Luna's CCA continues to rise, from 13.3\% to 18.0\%, while diagnostic accuracy stays between 60.4\% and 60.8\%. More cases therefore satisfy the interpretation requirements alongside the correct diagnosis, with little movement in the overall diagnostic rate. MedGemma-27B reaches 31.4--34.9\% diagnosis accuracy across the plotted budgets, with CCA at or below 0.2\%.

In Appendix~C, Qwen3.8-27B's accuracy on interpretation questions falls from 37.93\% with text alone to a mean of 22.98\% with one image, scoring a question as correct only when all its fields are correct. From four to 32 images, eight of the nine open-weight configurations with CCA at both budgets improve, with a median gain of 0.2 percentage points. Over the same comparison, Qwen3.8-27B gains diagnostic credit on 133 cases and loses it on 117. The corresponding CCA gains and losses are 57 and 28. Similar diagnosis scores can therefore conceal changes in which cases the model gets right.

\section{Discussion}
\label{sec:discussion}

RadTrace evaluates the account a model gives of a longitudinal case across independently answered questions. Gemini 3.8 Flash leads Claude Opus 5.5 on diagnostic accuracy. Opus leads on CCA (Figure~\ref{fig:main-results-overview}). Relatively high diagnostic accuracy also coexists with low CCA among general-purpose open-weight models.

Field scores and CCA show how accurately and completely the model supplies the requested evidence. The case-level audit checks whether claims are supported and whether independently generated answers can hold together. A lesion can grow over one interval and shrink over the next. Comparing claims therefore starts by matching the anatomical finding and the examination or interval. In Figure~\ref{fig:evaluation-protocol}, Qwen gives incompatible locations for the same conus tumor despite selecting the correct diagnosis. The supplementary justification audit also identifies a treatment inference based on a reversed interval change. Each finding gives a radiologist specific claims to revisit in the source studies.

The image-budget comparison shows that more visual input can improve the completeness of the case interpretation while aggregate diagnostic accuracy changes little (Figure~\ref{fig:random-image-repeats}). These results motivate evaluating which views help models recover the required observations and whether models can match the same finding across examinations.

Prior report-generation work represents clinical entities and their relations~\cite{jain2021radgraph} and uses reference-matched graph rewards to improve factual completeness and correctness~\cite{delbrouck2022semantic}. A verifiable case interpretation ties each consequential claim to its finding, supporting images, and comparison interval. This gives the radiologist a specific observation to check and a way to reconcile related claims across answers. Evaluation can test whether the cited evidence supports each claim, whether claims about the same comparison are compatible, and whether the model preserves uncertainty when a comparison is inconclusive.

\vspace{-12pt}\paragraph{Limitations}
The fixed cohort comprises public Radiopaedia teaching cases. Training exposure is unknown, and generalization to routine clinical case mixes remains open. The 85-image cap limits slice coverage (Appendices~A and B). The audit uses source text and metadata to assess eligible CCA failures. Physician review covers sampled questions and fill-in-the-blank grading (Appendix~B). Building on clinician evaluation of generated radiology reports~\cite{tanno2025collaboration}, image-based reader studies can validate the audit and measure how clinicians use the model's interpretations.

\section{Conclusion}
RadTrace makes the longitudinal case the unit of evaluation for medical visual reasoning. It brings independently answered diagnosis and interpretation questions together to assess whether the required imaging observations are accurate and complete and whether claims about the same finding and interval are supported and compatible. This connects diagnostic performance to the evidence a radiologist can inspect when deciding whether to rely on a model's interpretation.
\section*{LLM Usage Statement}
GPT-6.1 Sol generated provisional questions and reference answers and performed the subsequent error audit. DeepSeek-V4.1-Flash-1017 provided question-field grading and, under a separate inference configuration, one evaluation baseline. GPT-6.1 Terra assigned the descriptive clinical-task labels using a fixed question-level rubric. OpenAI Codex assisted with writing code and polishing the manuscript's language.
\clearpage
\onecolumn
\appendix
\addtocontents{toc}{\protect\setcounter{tocdepth}{2}}
\setcounter{tocdepth}{2}
\setcounter{table}{0}
\setcounter{figure}{0}
\setcounter{equation}{0}
\numberwithin{table}{section}
\numberwithin{figure}{section}
\numberwithin{equation}{section}
\renewcommand*{\cvprsect}[1]{\cvprsection[#1]{\texorpdfstring{\hskip -1em.~}{}#1}}
\renewcommand*{\cvprsubsect}[1]{\cvprsubsection[#1]{\texorpdfstring{\hskip -1em.~}{}#1}}
\makeatletter
\renewcommand*\l@subsection{\@dottedtocline{2}{1.3em}{2.45em}}
\makeatother
\section*{Appendix}
{\fontsize{13.5}{16.9}\selectfont
\renewcommand{\contentsname}{\fontsize{16}{18}\selectfont Contents}
\hypersetup{linktoc=all,linkcolor=cvprblue!55!black}
\tableofcontents
}
\clearpage
\section{Dataset Construction and Coverage}
\label{app:dataset}
\label{sec:supp_dataset_statistics}

\subsection{Source cases, questions, and reference answers}
\paragraph{Eligibility.}
We screened 68,418 Radiopaedia records~\cite{radiopaedia} for at least two clinically distinct, image-backed examinations or procedural states in the same patient and at least one multiframe anatomical series from computed tomography (CT) or magnetic resonance imaging (MRI). Contrast phases within a single examination counted as one state. We used the 3,257 eligible cases to write questions.

\paragraph{Question writing.}
GPT-6.1 Sol~\cite{openai2026gpt61sol} generated five choices from the source diagnosis and drafted diagnosis and interpretation questions and provisional references from the clinical presentation, findings, discussion, study metadata, and images. A text-only pass split reference components into scored fields for observations, relationships, and interpretations, preserving valid alternatives and uncertainty. Each case has one diagnosis question. Of the final 1,000 cases, 449 have two interpretation questions, 501 have three, 49 have four, and one has five.

\paragraph{Source support.}
All 2,602 interpretation references link to the source case and images. Of these, 2,556 (98.2\%) have a source quotation for at least one reference component and 2,458 (94.5\%) have one for every component. All 6,624 quotations match the archived source text verbatim. The sensitivity analysis in Appendix~\ref{sec:additional-diagnosis} uses the 597 cases in which every component has direct or partial support in the AI review and at least one verbatim source quotation. See Appendix~\ref{sec:supp_physician} for human review and Appendix~\ref{sec:complete_case_example} for a worked case.

\subsection{Text-only screening and final cohort selection}
\paragraph{Text-only screening.}
Of the 2,739 cases with diagnosis and interpretation results, 2,258 remained after 481 metadata exclusions. DeepSeek-V4-Pro-0813, gpt-oss-120b, and Qwen3-30B-A3B-Instruct-2507 each answered the diagnosis question for these cases from text alone. We excluded 1,087 cases that all three models diagnosed correctly and one case with an unresolved result. The 1,170 retained cases had three valid responses and at least one incorrect diagnosis. The retained pool spans 322 primary diagnosis categories under the International Classification of Diseases, 10th revision (ICD-10), down from 433 before text-only screening.

\paragraph{Selecting the 1,000 cases.}
From the remaining 1,170 cases, we selected 1,000, favoring cases that were harder to diagnose from text alone while maintaining coverage across age group, sex, anatomy, disease process, primary ICD category, ICD chapter, individual modalities or image types, and use of one or multiple image types per case. All labels across these eight variables remained represented. Their prevalence changed by at most 0.21 percentage points relative to the 1,170-case pool.

\clearpage
\subsection{Clinical tasks in interpretation questions}
\label{app:question-types-v2}
Figure~3(d) summarizes eight overlapping interpretation tasks. GPT-6.1 Terra~\cite{openai2026gpt61terra} assigned a label when the task was central to the question or necessary to answer it, using the question, required fields, reference components, clinical context, chronology, and cited-image metadata. Of the 2,602 questions, 2,451 carry at least two labels.

For longitudinal assessment, contrast phases of one examination count as one timepoint. For cross-study integration, acquisitions during a single procedure count as one examination. Combined positron emission tomography and CT (PET/CT) counts as cross-modality when answering requires linking metabolic and structural findings.

\par\medskip
\noindent\begin{minipage}{\linewidth}
\centering
\captionsetup{type=table}
\caption{Interpretation question types in Figure~3(d). Each row counts labeled questions and cases with at least one such question. For three questions, the need for cross-study integration was unclear.}
\label{tab:question-types-v2}
\renewcommand{\arraystretch}{1.16}
\begin{tabularx}{\linewidth}{@{}>{\raggedright\arraybackslash}p{.23\linewidth}>{\raggedright\arraybackslash}Xrr@{}}
\toprule Type & Required judgment & Questions & Cases \\
\midrule
Anatomic localization & Identify a structure, side, location, extent, path, or spatial relationship. & 2,215 & 997 \\
Imaging characterization & Describe appearance, including morphology, signal, attenuation, enhancement, or tissue composition. & 2,144 & 980 \\
Diagnostic discrimination & Use findings to support, exclude, distinguish, or classify a disease, injury, complication, subtype, or severity. & 1,543 & 879 \\
Mechanism / clinical implications & Explain how a finding relates to a cause, symptom, functional consequence, or procedure. & 1,221 & 794 \\
Evidence appraisal & Judge whether observations support an inference, whether they are comparable, or what further evidence is needed. & 1,097 & 763 \\
Longitudinal assessment & Assess change, stability, treatment response, or whether a finding matches across timepoints. & 495 & 418 \\
Cross-study integration & Compare or combine findings across distinct examinations, or judge whether a comparison is possible. & 958 & 671 \\
Cross-modality correlation & Relate findings across radiological modalities or assess whether the proposed correlation is possible. & 578 & 438 \\
\bottomrule\end{tabularx}
\end{minipage}

\subsection{Clinical coverage and images per case}

\begingroup
\newcommand{\cohortrow}[3]{%
  \par\addvspace{1.5pt}\noindent\begingroup\raggedright
  \hangindent=#1\relax\hangafter=1\relax
  \makebox[#1][l]{\textit{#2}}#3\par\endgroup}

\paragraph{Demographic and clinical coverage.}
AI assigned the labels below from the source records. Each case has one age group and one sex label, with unknowns recorded explicitly. Anatomy and disease process can have multiple labels per case. Figure~3(a) uses 1,130 anatomical assignments across 12 regions, with 118 cases contributing to more than one region.

\cohortrow{7.1em}{Age (years)}{$<18$~(88), 18--39~(220), 40--64~(340), 65+~(232), Unknown~(120).}

\cohortrow{7.1em}{Sex}{Female~(413), Male~(555), Unknown~(32).}

\cohortrow{7.1em}{Anatomy}{Abdomen / gastrointestinal~(122), Brain~(273), Cardiovascular~(88), Genitourinary~(79), Head / neck~(67), Hepatobiliary / pancreas~(79), Musculoskeletal~(163), Other~(3), Skin / soft tissue~(17), Spine~(61), Systemic~(26), Thorax / lung~(152).}

\cohortrow{7.1em}{Disease process}{Aspiration / toxic~(9), Congenital / developmental~(90), Degenerative~(18), Iatrogenic~(75), Immune mediated~(19), Infectious~(94), Inflammatory, non-infectious~(57), Metabolic / endocrine~(11), Neoplastic~(253), Obstructive~(47), Other~(88), Traumatic~(136), Unknown~(3), Vascular~(187).}

\paragraph{Source modalities and image types.}

Main-paper Figure~3(b) groups cases by their source labels, which include radiological modalities, pathology images, and photographs. Both CT and MRI are listed for 240 cases, and neither for two. Among cases with CT but no MRI, 212 list CT alone, 237 also list X-ray, and 130 list other types without X-ray. Among cases with MRI but no CT, the corresponding counts are 85, 45, and 49. In total, 702 cases have multiple source labels. Table~\ref{tab:source-label-combinations} gives the exact combinations.

\clearpage
\paragraph{Image and question counts per case.}
The main comparison retained all source images for 126 cases within the 85-image cap and used stratified selection for the other 874 (Appendix~\ref{sec:experimental-image-inputs}). On average, we retained 38.1\% of each case's images. Across all cases, we retained 80,579 of 470,335 images (17.1\%). In five cases, a single source study entry groups multiple acquisitions or procedural states.

\par\smallskip
\noindent\begin{minipage}{\linewidth}
\captionsetup{type=table}
\caption{\textbf{Distribution of images and questions across the 1,000 cases.} Images count once per case, even when shared by several questions. Required fields are summed across the interpretation questions in each case.}
\label{tab:case-image-question-counts}
\small
\renewcommand{\arraystretch}{1.12}
\begin{tabular*}{\linewidth}{@{\extracolsep{\fill}}lrrrrrrr@{}}
\toprule
Measure & Total & Mean & Min & 25th percentile & Median & 75th percentile & Max \\
\midrule
Source study entries & 2,899 & 2.90 & 1 & 2 & 3 & 3 & 9 \\
Source series & 9,755 & 9.76 & 2 & 5 & 8 & 12 & 92 \\
Source images & 470,335 & 470.34 & 4 & 158 & 327 & 624.25 & 5,891 \\
Selected input images & 80,579 & 80.58 & 4 & 85 & 85 & 85 & 85 \\
Interpretation questions & 2,602 & 2.60 & 2 & 2 & 3 & 3 & 5 \\
Required interpretation fields & 10,705 & 10.71 & 4 & 8 & 10 & 13 & 23 \\
\bottomrule
\end{tabular*}\end{minipage}\par
\smallskip

\paragraph{Source-label frequencies.}
Case counts by label were CT~(819), MRI~(419), X-ray~(319), ultrasound~(107), digital subtraction angiography (DSA)~(68), fluoroscopy~(48), pathology~(45), nuclear medicine~(43), annotated image~(29), photograph~(20), mammography~(2), and illustration~(1). In all, 298 cases had one label, 511 had two, 165 had three, 25 had four, and one had five.

\smallskip
\noindent\begin{minipage}{\linewidth}
\captionsetup{type=table}
\caption{\textbf{Exact combinations of source labels.} Of the 1,000 cases, 240 list both CT and MRI, 579 list CT without MRI, and 179 list MRI without CT. Rows list the full combination of additional labels. Blank cells indicate zero cases.}
\label{tab:source-label-combinations}
\small\setlength{\tabcolsep}{3pt}\renewcommand{\arraystretch}{1.12}
\begin{minipage}[t]{.48\linewidth}
\begin{tabularx}{\linewidth}[t]{@{}>{\raggedright\arraybackslash}Xrrr@{}}
\toprule
Additional source labels & CT+MRI & CT & MRI \\
\midrule
None & 145 & 212 & 85 \\
\addlinespace[3pt]
\multicolumn{4}{@{}l}{\itshape One additional type} \\
Annotated image & 2 & 9 & 4 \\
DSA & 12 & 35 & 3 \\
Fluoroscopy & 3 & 7 & 3 \\
Mammography &  &  & 1 \\
Nuclear medicine & 5 & 10 & 3 \\
Pathology & 15 & 3 & 11 \\
Photograph & 1 & 6 & 1 \\
Ultrasound & 10 & 39 & 16 \\
X-ray & 27 & 182 & 32 \\
\addlinespace[3pt]
\multicolumn{4}{@{}l}{\itshape Two additional types} \\
Annotated image + Nuclear medicine &  & 1 &  \\
Annotated image + Pathology & 1 & 2 & 1 \\
Annotated image + Photograph &  & 1 &  \\
Annotated image + X-ray & 1 & 4 &  \\
DSA + Fluoroscopy &  & 2 &  \\
DSA + Illustration &  & 1 &  \\
DSA + Pathology &  &  & 1 \\
DSA + Photograph &  &  & 1 \\
DSA + Ultrasound & 2 & 2 & 1 \\
DSA + X-ray &  & 5 & 1 \\
\bottomrule
\end{tabularx}
\end{minipage}\hfill
\begin{minipage}[t]{.48\linewidth}
\begin{tabularx}{\linewidth}[t]{@{}>{\raggedright\arraybackslash}Xrrr@{}}
\toprule
Additional source labels & CT+MRI & CT & MRI \\
\midrule
\multicolumn{4}{@{}l}{\itshape Two additional types (continued)} \\
Fluoroscopy + Ultrasound &  & 3 & 1 \\
Fluoroscopy + X-ray & 3 & 19 & 2 \\
Mammography + Ultrasound &  & 1 &  \\
Nuclear medicine + Pathology & 2 &  &  \\
Nuclear medicine + Ultrasound & 2 & 4 & 1 \\
Nuclear medicine + X-ray & 4 & 7 &  \\
Pathology + Photograph & 1 &  &  \\
Pathology + Ultrasound & 1 & 1 &  \\
Pathology + X-ray &  & 3 & 2 \\
Photograph + Ultrasound &  & 2 & 1 \\
Photograph + X-ray &  & 2 & 3 \\
Ultrasound + X-ray & 2 & 11 & 4 \\
\addlinespace[3pt]
\multicolumn{4}{@{}l}{\itshape Three additional types} \\
Annotated image + Nuclear medicine + X-ray &  & 1 &  \\
Annotated image + Ultrasound + X-ray &  & 1 &  \\
DSA + Fluoroscopy + X-ray &  & 1 &  \\
DSA + Pathology + Photograph & 1 &  &  \\
Fluoroscopy + Nuclear medicine + Ultrasound &  & 1 &  \\
Fluoroscopy + Nuclear medicine + X-ray &  & 1 &  \\
Fluoroscopy + Ultrasound + X-ray &  &  & 1 \\
\bottomrule
\end{tabularx}
\end{minipage}
\par\smallskip\noindent\textit{Neither CT nor MRI.} One case lists annotated image and nuclear medicine, and one lists fluoroscopy alone. These two cases complete the 77 observed combinations.
\end{minipage}\par
\endgroup

\clearpage
\subsection{Primary ICD-10 diagnosis categories and case map}
\label{sec:primary_icd_composition}

\paragraph{Primary diagnoses.}
GPT-6.1 Terra assigned a three-character ICD-10 code to the primary diagnosis in each source record. We checked each code against the 2019 WHO ICD-10 catalog with its COVID-19 update and used the catalog to identify its chapter. The 1,000 cases span 322 three-character categories across 20 chapters. The chapter headings give the colors used in Figure~3(c). Each entry lists the code, catalog title, and case count.

\paragraph{Case map.}
\label{sec:g_case_topic_map}
Each point in Figure~3(c) represents one case. We encoded its title, clinical presentation, study descriptions, captions, and findings with the MedCPT Query Encoder\footnote{Q.~Jin et al., \emph{Bioinformatics} 39(11), 2023. \url{https://huggingface.co/ncbi/MedCPT-Query-Encoder}.} and projected the resulting vectors into two dimensions with UMAP.\footnote{L.~McInnes, J.~Healy, and J.~Melville, arXiv:1802.03426, 2018.} Nearby points represent cases with similar text descriptions. Topic labels summarize local groups, and point colors show the ICD-10 chapter of the primary diagnosis.

\begingroup
\nolinenumbers
\small
\setlength{\columnsep}{2.2em}
\setlength{\multicolsep}{0.8\baselineskip}
\newcommand{\icdchapter}[4]{\par\addvspace{0.4\baselineskip}\begingroup\raggedright\noindent
  \textcolor[HTML]{#1}{\rule{0.72em}{0.72em}}\enspace
  \textbf{#2\enspace #3}\nobreak\hspace{0.4em}\mbox{($n=#4$)}\par\endgroup\nobreak}
\newcommand{\icdentry}[3]{\par\noindent
  \makebox[2.4em][l]{\textsf{\textbf{#1}}}%
  \parbox[t]{\dimexpr\linewidth-4.4em\relax}{\raggedright #2\rule[-2pt]{0pt}{2pt}}%
  \makebox[2em][r]{(#3)}\par}
\begin{multicols}{2}
\setlength{\parindent}{0pt}
\raggedcolumns
\frenchspacing

\icdchapter{8FAAB9}{I}{Certain infectious and parasitic diseases}{41}
\icdentry{A04}{Other bacterial intestinal infections}{1}
\icdentry{A06}{Amoebiasis}{1}
\icdentry{A17}{Tuberculosis of nervous system}{2}
\icdentry{A18}{Tuberculosis of other organs}{6}
\icdentry{A19}{Miliary tuberculosis}{3}
\icdentry{A24}{Glanders and melioidosis}{1}
\icdentry{A31}{Infection due to other mycobacteria}{1}
\icdentry{A41}{Other sepsis}{1}
\icdentry{A42}{Actinomycosis}{1}
\icdentry{A78}{Q fever}{1}
\icdentry{A81}{Atypical virus infections of central nervous system}{3}
\icdentry{B00}{Herpesviral [herpes simplex] infections}{1}
\icdentry{B34}{Viral infection of unspecified site}{1}
\icdentry{B38}{Coccidioidomycosis}{2}
\icdentry{B39}{Histoplasmosis}{1}
\icdentry{B44}{Aspergillosis}{2}
\icdentry{B45}{Cryptococcosis}{2}
\icdentry{B49}{Unspecified mycosis}{1}
\icdentry{B67}{Echinococcosis}{7}
\icdentry{B69}{Cysticercosis}{2}
\icdentry{B94}{Sequelae of other and unspecified infectious and parasitic diseases}{1}

\icdchapter{E8B4A0}{II}{Neoplasms}{248}
\icdentry{C16}{Malignant neoplasm of stomach}{1}
\icdentry{C22}{Malignant neoplasm of liver and intrahepatic bile ducts}{9}
\icdentry{C23}{Malignant neoplasm of gallbladder}{2}
\icdentry{C25}{Malignant neoplasm of pancreas}{2}
\icdentry{C31}{Malignant neoplasm of accessory sinuses}{1}
\icdentry{C34}{Malignant neoplasm of bronchus and lung}{17}
\icdentry{C37}{Malignant neoplasm of thymus}{1}
\icdentry{C38}{Malignant neoplasm of heart, mediastinum and pleura}{3}
\icdentry{C40}{Malignant neoplasm of bone and articular cartilage of limbs}{4}
\icdentry{C41}{Malignant neoplasm of bone and articular cartilage of other and unspecified sites}{3}
\icdentry{C43}{Malignant melanoma of skin}{1}
\icdentry{C44}{Other malignant neoplasms of skin}{1}
\icdentry{C45}{Mesothelioma}{2}
\icdentry{C46}{Kaposi sarcoma}{1}
\icdentry{C48}{Malignant neoplasm of retroperitoneum and peritoneum}{1}
\icdentry{C49}{Malignant neoplasm of other connective and soft tissue}{4}
\icdentry{C50}{Malignant neoplasm of breast}{1}
\icdentry{C53}{Malignant neoplasm of cervix uteri}{1}
\icdentry{C54}{Malignant neoplasm of corpus uteri}{1}
\icdentry{C56}{Malignant neoplasm of ovary}{1}
\icdentry{C62}{Malignant neoplasm of testis}{3}
\icdentry{C64}{Malignant neoplasm of kidney, except renal pelvis}{8}
\icdentry{C67}{Malignant neoplasm of bladder}{1}
\icdentry{C70}{Malignant neoplasm of meninges}{1}
\icdentry{C71}{Malignant neoplasm of brain}{31}
\icdentry{C72}{Malignant neoplasm of spinal cord, cranial nerves and other parts of central nervous system}{1}
\icdentry{C73}{Malignant neoplasm of thyroid gland}{1}
\icdentry{C75}{Malignant neoplasm of other endocrine glands and related structures}{1}
\icdentry{C78}{Secondary malignant neoplasm of respiratory and digestive organs}{5}
\icdentry{C79}{Secondary malignant neoplasm of other and unspecified sites}{11}
\icdentry{C82}{Follicular lymphoma}{1}
\icdentry{C83}{Non-follicular lymphoma}{20}
\icdentry{C85}{Other and unspecified types of non-Hodgkin lymphoma}{11}
\icdentry{C88}{Malignant immunoproliferative diseases}{1}
\icdentry{C90}{Multiple myeloma and malignant plasma cell neoplasms}{6}
\icdentry{D05}{Carcinoma in situ of breast}{1}
\icdentry{D13}{Benign neoplasm of other and ill-defined parts of digestive system}{2}
\icdentry{D14}{Benign neoplasm of middle ear and respiratory system}{4}
\icdentry{D15}{Benign neoplasm of other and unspecified intrathoracic organs}{2}
\icdentry{D16}{Benign neoplasm of bone and articular cartilage}{13}
\icdentry{D17}{Benign lipomatous neoplasm}{1}
\icdentry{D18}{Haemangioma and lymphangioma, any site}{11}
\icdentry{D21}{Other benign neoplasms of connective and other soft tissue}{2}
\icdentry{D25}{Leiomyoma of uterus}{3}
\icdentry{D27}{Benign neoplasm of ovary}{2}
\icdentry{D30}{Benign neoplasm of urinary organs}{4}
\icdentry{D32}{Benign neoplasm of meninges}{6}
\icdentry{D33}{Benign neoplasm of brain and other parts of central nervous system}{9}
\icdentry{D35}{Benign neoplasm of other and unspecified endocrine glands}{2}
\icdentry{D36}{Benign neoplasm of other and unspecified sites}{10}
\icdentry{D37}{Neoplasm of uncertain or unknown behaviour of oral cavity and digestive organs}{4}
\icdentry{D38}{Neoplasm of uncertain or unknown behaviour of middle ear and respiratory and intrathoracic organs}{2}
\icdentry{D41}{Neoplasm of uncertain or unknown behaviour of urinary organs}{1}
\icdentry{D42}{Neoplasm of uncertain or unknown behaviour of meninges}{2}
\icdentry{D43}{Neoplasm of uncertain or unknown behaviour of brain and central nervous system}{1}
\icdentry{D44}{Neoplasm of uncertain or unknown behaviour of endocrine glands}{1}
\icdentry{D47}{Other neoplasms of uncertain or unknown behaviour of lymphoid, haematopoietic and related tissue}{2}
\icdentry{D48}{Neoplasm of uncertain or unknown behaviour of other and unspecified sites}{4}

\icdchapter{B4BC85}{III}{Diseases of the blood and blood-forming organs and certain disorders involving the immune mechanism}{18}
\icdentry{D57}{Sickle-cell disorders}{1}
\icdentry{D68}{Other coagulation defects}{1}
\icdentry{D73}{Diseases of spleen}{5}
\icdentry{D76}{Other specified diseases with participation of lymphoreticular and reticulohistiocytic tissue}{4}
\icdentry{D86}{Sarcoidosis}{6}
\icdentry{D89}{Other disorders involving the immune mechanism, not elsewhere classified}{1}

\icdchapter{C5A0BF}{IV}{Endocrine, nutritional and metabolic diseases}{14}
\icdentry{E04}{Other nontoxic goitre}{1}
\icdentry{E11}{Type 2 diabetes mellitus}{1}
\icdentry{E23}{Hypofunction and other disorders of pituitary gland}{4}
\icdentry{E27}{Other disorders of adrenal gland}{2}
\icdentry{E32}{Diseases of thymus}{1}
\icdentry{E71}{Disorders of branched-chain amino-acid metabolism and fatty-acid metabolism}{1}
\icdentry{E72}{Other disorders of amino-acid metabolism}{1}
\icdentry{E85}{Amyloidosis}{2}
\icdentry{E88}{Other metabolic disorders}{1}

\icdchapter{E2CA86}{VI}{Diseases of the nervous system}{51}
\icdentry{G03}{Meningitis due to other and unspecified causes}{2}
\icdentry{G04}{Encephalitis, myelitis and encephalomyelitis}{7}
\icdentry{G06}{Intracranial and intraspinal abscess and granuloma}{6}
\icdentry{G11}{Hereditary ataxia}{1}
\icdentry{G23}{Other degenerative diseases of basal ganglia}{2}
\icdentry{G31}{Other degenerative diseases of nervous system, not elsewhere classified}{1}
\icdentry{G35}{Multiple sclerosis}{2}
\icdentry{G36}{Other acute disseminated demyelination}{1}
\icdentry{G37}{Other demyelinating diseases of central nervous system}{1}
\icdentry{G45}{Transient cerebral ischaemic attacks and related syndromes}{1}
\icdentry{G52}{Disorders of other cranial nerves}{1}
\icdentry{G70}{Myasthenia gravis and other myoneural disorders}{1}
\icdentry{G90}{Disorders of autonomic nervous system}{1}
\icdentry{G91}{Hydrocephalus}{1}
\icdentry{G92}{Toxic encephalopathy}{1}
\icdentry{G93}{Other disorders of brain}{12}
\icdentry{G95}{Other diseases of spinal cord}{4}
\icdentry{G96}{Other disorders of central nervous system}{2}
\icdentry{G97}{Postprocedural disorders of nervous system, not elsewhere classified}{4}

\icdchapter{A5ABD0}{VII}{Diseases of the eye and adnexa}{2}
\icdentry{H43}{Disorders of vitreous body}{2}

\icdchapter{D7999C}{VIII}{Diseases of the ear and mastoid process}{3}
\icdentry{H66}{Suppurative and unspecified otitis media}{1}
\icdentry{H70}{Mastoiditis and related conditions}{1}
\icdentry{H71}{Cholesteatoma of middle ear}{1}

\icdchapter{A9CEBC}{IX}{Diseases of the circulatory system}{129}
\icdentry{I21}{Acute myocardial infarction}{1}
\icdentry{I26}{Pulmonary embolism}{6}
\icdentry{I27}{Other pulmonary heart diseases}{1}
\icdentry{I28}{Other diseases of pulmonary vessels}{1}
\icdentry{I30}{Acute pericarditis}{1}
\icdentry{I31}{Other diseases of pericardium}{3}
\icdentry{I50}{Heart failure}{1}
\icdentry{I60}{Subarachnoid haemorrhage}{8}
\icdentry{I61}{Intracerebral haemorrhage}{9}
\icdentry{I62}{Other nontraumatic intracranial haemorrhage}{1}
\icdentry{I63}{Cerebral infarction}{39}
\icdentry{I64}{Stroke, not specified as haemorrhage or infarction}{1}
\icdentry{I65}{Occlusion and stenosis of precerebral arteries, not resulting in cerebral infarction}{3}
\icdentry{I66}{Occlusion and stenosis of cerebral arteries, not resulting in cerebral infarction}{1}
\icdentry{I67}{Other cerebrovascular diseases}{12}
\icdentry{I69}{Sequelae of cerebrovascular disease}{2}
\icdentry{I71}{Aortic aneurysm and dissection}{13}
\icdentry{I72}{Other aneurysm and dissection}{7}
\icdentry{I74}{Arterial embolism and thrombosis}{1}
\icdentry{I77}{Other disorders of arteries and arterioles}{9}
\icdentry{I80}{Phlebitis and thrombophlebitis}{1}
\icdentry{I82}{Other venous embolism and thrombosis}{1}
\icdentry{I86}{Varicose veins of other sites}{3}
\icdentry{I87}{Other disorders of veins}{1}
\icdentry{I97}{Postprocedural disorders of circulatory system, not elsewhere classified}{3}

\icdchapter{AFCCD0}{X}{Diseases of the respiratory system}{45}
\icdentry{J13}{Pneumonia due to Streptococcus pneumoniae}{1}
\icdentry{J15}{Bacterial pneumonia, not elsewhere classified}{2}
\icdentry{J18}{Pneumonia, organism unspecified}{6}
\icdentry{J33}{Nasal polyp}{1}
\icdentry{J39}{Other diseases of upper respiratory tract}{1}
\icdentry{J62}{Pneumoconiosis due to dust containing silica}{1}
\icdentry{J69}{Pneumonitis due to solids and liquids}{1}
\icdentry{J70}{Respiratory conditions due to other external agents}{4}
\icdentry{J81}{Pulmonary oedema}{2}
\icdentry{J82}{Pulmonary eosinophilia, not elsewhere classified}{1}
\icdentry{J84}{Other interstitial pulmonary diseases}{5}
\icdentry{J85}{Abscess of lung and mediastinum}{4}
\icdentry{J90}{Pleural effusion, not elsewhere classified}{3}
\icdentry{J92}{Pleural plaque}{2}
\icdentry{J93}{Pneumothorax}{1}
\icdentry{J94}{Other pleural conditions}{1}
\icdentry{J95}{Postprocedural respiratory disorders, not elsewhere classified}{3}
\icdentry{J98}{Other respiratory disorders}{6}

\icdchapter{D4BDCC}{XI}{Diseases of the digestive system}{95}
\icdentry{K08}{Other disorders of teeth and supporting structures}{1}
\icdentry{K09}{Cysts of oral region, not elsewhere classified}{1}
\icdentry{K11}{Diseases of salivary glands}{2}
\icdentry{K12}{Stomatitis and related lesions}{1}
\icdentry{K22}{Other diseases of oesophagus}{2}
\icdentry{K26}{Duodenal ulcer}{1}
\icdentry{K28}{Gastrojejunal ulcer}{1}
\icdentry{K29}{Gastritis and duodenitis}{1}
\icdentry{K31}{Other diseases of stomach and duodenum}{1}
\icdentry{K35}{Acute appendicitis}{4}
\icdentry{K36}{Other appendicitis}{1}
\icdentry{K43}{Ventral hernia}{3}
\icdentry{K44}{Diaphragmatic hernia}{2}
\icdentry{K45}{Other abdominal hernia}{1}
\icdentry{K50}{Crohn disease [regional enteritis]}{1}
\icdentry{K51}{Ulcerative colitis}{2}
\icdentry{K55}{Vascular disorders of intestine}{3}
\icdentry{K56}{Paralytic ileus and intestinal obstruction without hernia}{11}
\icdentry{K57}{Diverticular disease of intestine}{9}
\icdentry{K63}{Other diseases of intestine}{4}
\icdentry{K65}{Peritonitis}{3}
\icdentry{K66}{Other disorders of peritoneum}{1}
\icdentry{K71}{Toxic liver disease}{1}
\icdentry{K75}{Other inflammatory liver diseases}{4}
\icdentry{K76}{Other diseases of liver}{5}
\icdentry{K80}{Cholelithiasis}{9}
\icdentry{K82}{Other diseases of gallbladder}{2}
\icdentry{K83}{Other diseases of biliary tract}{1}
\icdentry{K85}{Acute pancreatitis}{6}
\icdentry{K86}{Other diseases of pancreas}{2}
\icdentry{K90}{Intestinal malabsorption}{1}
\icdentry{K91}{Postprocedural disorders of digestive system, not elsewhere classified}{5}
\icdentry{K92}{Other diseases of digestive system}{3}

\icdchapter{A9BE98}{XII}{Diseases of the skin and subcutaneous tissue}{2}
\icdentry{L03}{Cellulitis}{1}
\icdentry{L73}{Other follicular disorders}{1}

\icdchapter{E3BF94}{XIII}{Diseases of the musculoskeletal system and connective tissue}{63}
\icdentry{M05}{Seropositive rheumatoid arthritis}{1}
\icdentry{M11}{Other crystal arthropathies}{1}
\icdentry{M12}{Other specific arthropathies}{2}
\icdentry{M16}{Coxarthrosis [arthrosis of hip]}{2}
\icdentry{M23}{Internal derangement of knee}{2}
\icdentry{M24}{Other specific joint derangements}{1}
\icdentry{M25}{Other joint disorders, not elsewhere classified}{3}
\icdentry{M31}{Other necrotizing vasculopathies}{1}
\icdentry{M33}{Dermatopolymyositis}{2}
\icdentry{M34}{Systemic sclerosis}{1}
\icdentry{M45}{Ankylosing spondylitis}{1}
\icdentry{M46}{Other inflammatory spondylopathies}{2}
\icdentry{M47}{Spondylosis}{1}
\icdentry{M48}{Other spondylopathies}{2}
\icdentry{M50}{Cervical disc disorders}{2}
\icdentry{M51}{Other intervertebral disc disorders}{4}
\icdentry{M60}{Myositis}{2}
\icdentry{M65}{Synovitis and tenosynovitis}{1}
\icdentry{M67}{Other disorders of synovium and tendon}{2}
\icdentry{M71}{Other bursopathies}{2}
\icdentry{M72}{Fibroblastic disorders}{2}
\icdentry{M79}{Other soft tissue disorders, not elsewhere classified}{2}
\icdentry{M80}{Osteoporosis with pathological fracture}{1}
\icdentry{M81}{Osteoporosis without pathological fracture}{1}
\icdentry{M84}{Disorders of continuity of bone}{3}
\icdentry{M85}{Other disorders of bone density and structure}{11}
\icdentry{M86}{Osteomyelitis}{4}
\icdentry{M87}{Osteonecrosis}{1}
\icdentry{M88}{Paget disease of bone [osteitis deformans]}{1}
\icdentry{M89}{Other disorders of bone}{2}

\icdchapter{B4A2BF}{XIV}{Diseases of the genitourinary system}{21}
\icdentry{N12}{Tubulo-interstitial nephritis, not specified as acute or chronic}{2}
\icdentry{N13}{Obstructive and reflux uropathy}{3}
\icdentry{N15}{Other renal tubulo-interstitial diseases}{2}
\icdentry{N20}{Calculus of kidney and ureter}{1}
\icdentry{N28}{Other disorders of kidney and ureter, not elsewhere classified}{5}
\icdentry{N32}{Other disorders of bladder}{1}
\icdentry{N49}{Inflammatory disorders of male genital organs, not elsewhere classified}{1}
\icdentry{N80}{Endometriosis}{1}
\icdentry{N82}{Fistulae involving female genital tract}{1}
\icdentry{N85}{Other noninflammatory disorders of uterus, except cervix}{1}
\icdentry{N99}{Postprocedural disorders of genitourinary system, not elsewhere classified}{3}

\icdchapter{D6A9B5}{XV}{Pregnancy, childbirth and the puerperium}{2}
\icdentry{O14}{Pre-eclampsia}{1}
\icdentry{O22}{Venous complications and haemorrhoids in pregnancy}{1}

\icdchapter{BDCDA4}{XVI}{Certain conditions originating in the perinatal period}{5}
\icdentry{P25}{Interstitial emphysema and related conditions originating in the perinatal period}{2}
\icdentry{P52}{Intracranial nontraumatic haemorrhage of fetus and newborn}{1}
\icdentry{P54}{Other neonatal haemorrhages}{1}
\icdentry{P91}{Other disturbances of cerebral status of newborn}{1}

\icdchapter{D7CEB6}{XVII}{Congenital malformations, deformations and chromosomal abnormalities}{83}
\icdentry{Q01}{Encephalocele}{1}
\icdentry{Q03}{Congenital hydrocephalus}{2}
\icdentry{Q04}{Other congenital malformations of brain}{7}
\icdentry{Q05}{Spina bifida}{1}
\icdentry{Q07}{Other congenital malformations of nervous system}{1}
\icdentry{Q10}{Congenital malformations of eyelid, lacrimal apparatus and orbit}{1}
\icdentry{Q14}{Congenital malformations of posterior segment of eye}{1}
\icdentry{Q20}{Congenital malformations of cardiac chambers and connections}{1}
\icdentry{Q24}{Other congenital malformations of heart}{1}
\icdentry{Q25}{Congenital malformations of great arteries}{2}
\icdentry{Q26}{Congenital malformations of great veins}{5}
\icdentry{Q27}{Other congenital malformations of peripheral vascular system}{4}
\icdentry{Q28}{Other congenital malformations of circulatory system}{9}
\icdentry{Q32}{Congenital malformations of trachea and bronchus}{2}
\icdentry{Q33}{Congenital malformations of lung}{6}
\icdentry{Q34}{Other congenital malformations of respiratory system}{1}
\icdentry{Q40}{Other congenital malformations of upper alimentary tract}{1}
\icdentry{Q43}{Other congenital malformations of intestine}{2}
\icdentry{Q44}{Congenital malformations of gallbladder, bile ducts and liver}{3}
\icdentry{Q45}{Other congenital malformations of digestive system}{1}
\icdentry{Q52}{Other congenital malformations of female genitalia}{1}
\icdentry{Q56}{Indeterminate sex and pseudohermaphroditism}{1}
\icdentry{Q61}{Cystic kidney disease}{2}
\icdentry{Q62}{Congenital obstructive defects of renal pelvis and congenital malformations of ureter}{3}
\icdentry{Q63}{Other congenital malformations of kidney}{1}
\icdentry{Q66}{Congenital deformities of feet}{1}
\icdentry{Q74}{Other congenital malformations of limb(s)}{2}
\icdentry{Q76}{Congenital malformations of spine and bony thorax}{2}
\icdentry{Q77}{Osteochondrodysplasia with defects of growth of tubular bones and spine}{1}
\icdentry{Q78}{Other osteochondrodysplasias}{2}
\icdentry{Q79}{Congenital malformations of the musculoskeletal system, not elsewhere classified}{3}
\icdentry{Q85}{Phakomatoses, not elsewhere classified}{6}
\icdentry{Q87}{Other specified congenital malformation syndromes affecting multiple systems}{1}
\icdentry{Q89}{Other congenital malformations, not elsewhere classified}{5}

\icdchapter{ADC0DE}{XVIII}{Symptoms, signs and abnormal clinical and laboratory findings, not elsewhere classified}{6}
\icdentry{R33}{Retention of urine}{1}
\icdentry{R90}{Abnormal findings on diagnostic imaging of central nervous system}{5}

\icdchapter{B6C4C7}{XIX}{Injury, poisoning and certain other consequences of external causes}{168}
\icdentry{S00}{Superficial injury of head}{1}
\icdentry{S02}{Fracture of skull and facial bones}{4}
\icdentry{S05}{Injury of eye and orbit}{1}
\icdentry{S06}{Intracranial injury}{27}
\icdentry{S09}{Other and unspecified injuries of head}{1}
\icdentry{S12}{Fracture of neck}{4}
\icdentry{S13}{Dislocation, sprain and strain of joints and ligaments at neck level}{2}
\icdentry{S14}{Injury of nerves and spinal cord at neck level}{1}
\icdentry{S22}{Fracture of rib(s), sternum and thoracic spine}{2}
\icdentry{S25}{Injury of blood vessels of thorax}{4}
\icdentry{S26}{Injury of heart}{1}
\icdentry{S27}{Injury of other and unspecified intrathoracic organs}{2}
\icdentry{S32}{Fracture of lumbar spine and pelvis}{5}
\icdentry{S35}{Injury of blood vessels at abdomen, lower back and pelvis level}{2}
\icdentry{S36}{Injury of intra-abdominal organs}{7}
\icdentry{S37}{Injury of urinary and pelvic organs}{5}
\icdentry{S42}{Fracture of shoulder and upper arm}{2}
\icdentry{S43}{Dislocation, sprain and strain of joints and ligaments of shoulder girdle}{2}
\icdentry{S49}{Other and unspecified injuries of shoulder and upper arm}{1}
\icdentry{S52}{Fracture of forearm}{9}
\icdentry{S53}{Dislocation, sprain and strain of joints and ligaments of elbow}{1}
\icdentry{S63}{Dislocation, sprain and strain of joints and ligaments at wrist and hand level}{1}
\icdentry{S72}{Fracture of femur}{5}
\icdentry{S73}{Dislocation, sprain and strain of joint and ligaments of hip}{1}
\icdentry{S76}{Injury of muscle and tendon at hip and thigh level}{4}
\icdentry{S82}{Fracture of lower leg, including ankle}{11}
\icdentry{S83}{Dislocation, sprain and strain of joints and ligaments of knee}{2}
\icdentry{S92}{Fracture of foot, except ankle}{5}
\icdentry{S93}{Dislocation, sprain and strain of joints and ligaments at ankle and foot level}{4}
\icdentry{T17}{Foreign body in respiratory tract}{2}
\icdentry{T18}{Foreign body in alimentary tract}{4}
\icdentry{T75}{Effects of other external causes}{1}
\icdentry{T79}{Certain early complications of trauma, not elsewhere classified}{3}
\icdentry{T81}{Complications of procedures, not elsewhere classified}{15}
\icdentry{T82}{Complications of cardiac and vascular prosthetic devices, implants and grafts}{9}
\icdentry{T83}{Complications of genitourinary prosthetic devices, implants and grafts}{2}
\icdentry{T84}{Complications of internal orthopaedic prosthetic devices, implants and grafts}{5}
\icdentry{T85}{Complications of other internal prosthetic devices, implants and grafts}{7}
\icdentry{T86}{Failure and rejection of transplanted organs and tissues}{1}
\icdentry{T88}{Other complications of surgical and medical care, not elsewhere classified}{1}
\icdentry{T92}{Sequelae of injuries of upper limb}{1}

\icdchapter{DBB9AB}{XXI}{Factors influencing health status and contact with health services}{1}
\icdentry{Z96}{Presence of other functional implants}{1}

\icdchapter{C3C5B7}{XXII}{Codes for special purposes}{3}
\icdentry{U07}{Emergency use of U07}{2}
\icdentry{U09}{Post COVID-19 condition}{1}
\end{multicols}
\endgroup

\clearpage
\section{Evaluation Protocols and Human Review}
\label{app:experimental-setup}
\label{sec:supp_methods}
\subsection{Model inputs and image selection}
\label{sec:experimental-image-inputs}
Table~\ref{tab:main-results-complete} lists all 33 model configurations with their source references.
Each request contains one question and the same case history, timing note, and selected images for that case. The note records dates, intervals, or procedural states and marks uncertain timing. It establishes chronology independently of study IDs. Before each image we give its source index, study ID linking it to the note, and available series, modality, view, and sequence metadata. The question follows the images. We withhold source titles, discussions, reference answers, and earlier responses (Appendix~\ref{sec:appendix_inference_prompts}).

\paragraph{Main 85-image cap.}
We keep all source images in cases with at most 85. For larger cases, we group by study, series, modality, and view, preserving small groups and sampling long stacks at roughly equal intervals, including endpoints. In three cases (RP156012, RP171639, RP177361), fitting the cap required omitting some series or endpoints while retaining all studies and major modality/view groups. Deduplication maps 89 source positions to 85 images in RP219107. The selected bank contains 80,579 images across 877 cases with 85 images and 123 with fewer.

\paragraph{Image-budget comparisons.}
Successive deterministic budgets retain the images from the prior budget up to 85. Selection starts at the midpoint of the largest group and prioritizes distinct studies, modalities, and groups before adding spatially separated frames. Text-only requests contain the history, timing note, and question. Complete-case accuracy (CCA) uses diagnosis and interpretation answers from the same budget.

For GPT-6 Luna, Qwen3.8-27B, and HuatuoGPT-3-27B, we draw ten pairs per case from the selected images without replacement within each pair. Within each run, the same pair per case is used across models and questions. The one-image condition uses the first draw, and the two-image condition presents both images in source order. We report the mean and pointwise 95\% Student-$t$ intervals across ten runs, reflecting image draws and generation on the fixed cohort (Appendix~\ref{sec:supp_expanded}).

\paragraph{Ordered-stack comparisons.}
\label{sec:supp-huatuo-omnict-settings}
Stacks use ordered rendered slices from one series, without original physical geometry or Hounsfield units. For ClinFusion and Med-2E3, 975 of 1,000 cases have eligible stacks in the selected bank. The remaining 25 retain independent images. OmniCT compares independent images with ordered CT/MRI stacks plus the remaining 2D images. Its adapter uses ten centers and neighboring slices as color channels, encoding at most 30 distinct slices per stack. The 85-image cap applies before encoding.

Full-source stack arms retain selected images and add eligible same-series stacks and remaining 2D images beyond the cap. Paired cohorts are defined before grading. ClinFusion and Med-2E3 share 503 cases with complete outputs and source coverage in all four arms. The 227 OmniCT pairs share the same source images and display decoder (Table~\ref{tab:selected85-paired}).

\subsection{Diagnosis, interpretation, and complete-case scoring}
\label{sec:experimental-scoring}
We score each extracted diagnosis against the reference choice. A common parser extracts one final field per requested interpretation detail. With model identity masked, DeepSeek-V4.1-Flash-1017~\cite{deepseek2026flash1017} grades the fields using the question, reference components, and field-specific instructions. It accepts equivalent wording, specified alternatives, and warranted uncertainty.

We schedule 1,000 diagnosis and 2,602 interpretation questions per configuration. Failed requests and missing or structurally invalid final answers earn zero on all scheduled items in that request. Appendix~\ref{sec:appendix_field_judge_prompt} gives the grading prompt.
\begingroup\small
\begin{description}[font=\normalfont\itshape,style=unboxed,leftmargin=1.25em,labelindent=0pt,labelsep=.33em,nosep,topsep=2pt]
\item[Field accuracy] is the fraction of the 10,705 required interpretation fields graded correct. Partial, incorrect, missing, and unscorable fields receive zero.
\item[Whole-question accuracy] is the fraction of interpretation questions with every required field correct. Both interpretation scores count answers regardless of diagnosis.
\item[CCA] is the fraction of cases with a correct diagnosis and full credit on every interpretation question.
\end{description}
\endgroup

Cumulative scores use the same 1,000 cases. Step $k$ requires a correct diagnosis and full credit on the first $k$ follow-ups in reference order, breaking ties by numeric question ID. A case with fewer follow-ups carries its result forward. CCA also includes the fifth follow-up for the one case with five.

\Needspace{8\baselineskip}
\subsection{Case-level error audit}
\label{sec:experimental-audit}
An answer set groups one model's independent answers to all questions in one case. With model identity masked, GPT-6.1 Sol audits the answers and visible explanations against questions, references, case history, timing, and acquisition metadata in text form. Each finding points to a claim or unmet requirement and supporting evidence (Appendix~\ref{sec:appendix_ordinary_audit_prompt}).

\smallskip\noindent\textbf{Evidence and reasoning errors.} Each distinct content error receives one primary label among visual evidence (E1), clinical context (E2), medical knowledge (E3), non-temporal integration or inference (E4), longitudinal integration (E5), or required-content omission (E6). E1 covers finding description (E1a), anatomical identity or localization (E1b), spatial relationships or correspondence (E1c), and image identity or citation (E1d). The spatial rate counts sets with E1b or E1c once. E5 covers order, correspondence, change, or stability across time.

\smallskip\noindent\textbf{Cross-answer conflicts (C1).} The auditor must quote incompatible claims from two answers to different questions about the same entity, attribute, timepoint or interval, and conditions, with comparable scope and certainty.

\smallskip\noindent\textbf{Within-response justification failures (C2).} C2 flags incompatible claims within one response under the same matching criteria, or a complete, independently assessable conclusion explicitly based on a premise refuted by reliable evidence. The combined C1-or-C2 rate counts each flagged set once.

\smallskip\noindent\textbf{Audit denominators.} Across 13 configurations, we selected 10,484 sets that failed the complete-case criterion at audit time. Of the 10,213 with complete audit results, including E1 subtypes, 5,821 have a correct diagnosis and 4,392 have a wrong, missing, or ambiguous diagnosis. All categories share the eligible denominator within each model and diagnosis group, including unresolved judgments. A set counts once per supported category and may count in several. Differences between diagnosis groups use pointwise 95\% intervals from 5,000 case-bootstrap replicates stratified by diagnosis correctness. Table~\ref{tab:matched-audit-cases} compares 239 shared cases from the original seven configurations.

\subsection{Human review of questions, grades, and error labels}
\label{sec:supp_physician}
Seven annotators with formal medical training and at least two years of clinical experience contributed to the review. Two also had clinician-scientist training or experience.

\smallskip\noindent\textbf{Medical correctness of questions and reference answers.} The annotation team judged 306 of the 309 question--reference pairs included in the analysis to be medically correct (99.0\%).

\smallskip\noindent\textbf{Agreement on question fields.} The team rated individual question fields across 173 cases. The team agreed with the automated grade in 602 of 649 ratings (92.8\%). Each rating covered one required field, and repeated ratings counted separately. The team could see the question, reference answer, extracted answer, automated grade, and grading rationale.

\smallskip\noindent\textbf{Agreement with case-level error judgments.} Physicians reviewed 20 cases for six content error types (E1--E6) and one combined consistency label (C1 or C2). Of the 140 judgments, 136 agreed with the automated labels, two disagreed, and two were indeterminate. Agreement among determinate judgments was 136/138 (98.6\%).

\clearpage
\section{Model Performance and Error Analysis}
\label{app:additional-results}
\subsection{Diagnosis, interpretation, and complete-case accuracy}
\label{sec:additional-diagnosis}
\begingroup
\renewenvironment{table*}[1][]{\noindent\begin{minipage}{\textwidth}\captionsetup{type=table}}{\end{minipage}}
\begin{table*}[t]
\caption{\textbf{Diagnosis and cumulative interpretation accuracy (\%).} Case-level scores use the same 1,000 cases and field accuracy uses 10,705 required fields. \mbox{+ followup-Q$k$} requires a correct diagnosis and full credit through follow-up $k$ or on all available follow-ups if fewer. \mbox{+ followup-Q4} and CCA have identical reported values across all 33 configurations. $\dagger$ Independent 2D adaptation. $\ddagger$ 2.5D stacks with residual 2D images. See Appendix~\ref{sec:supp_expanded} for full-source results.}
\label{tab:main-results-complete}
\centering
\begingroup
\definecolor{mtink}{RGB}{30,65,83}
\definecolor{mtmuted}{RGB}{105,114,119}
\definecolor{mtjoint}{RGB}{235,245,243}
\definecolor{mtband}{RGB}{242,246,248}
\definecolor{mtseparator}{RGB}{222,228,231}
\fontsize{9}{10.7}\selectfont
\setlength{\tabcolsep}{2.7pt}
\renewcommand{\arraystretch}{1.05}
\setlength{\aboverulesep}{2pt}
\setlength{\belowrulesep}{2pt}
\begin{tabular*}{\textwidth}{@{}ll@{\extracolsep{\fill}}rrrr>{\columncolor{mtjoint}}r>{\color{mtmuted}}r@{}}
\toprule
\multirow{3}{*}{\textbf{Family}} & \multirow{3}{*}{\textbf{Variant / input}} & \multicolumn{5}{c}{\textcolor{mtink}{\textbf{Diagnosis + cumulative interpretation questions}}} & \multirow{2}{*}{\shortstack{\textbf{Field}\\\textbf{accuracy}}} \\
\cmidrule(lr){3-7}
 & & \textbf{Diagnosis} & \textbf{+ followup-Q1} & \textbf{+ followup-Q2} & \textbf{+ followup-Q3} & \textcolor{mtink}{\textbf{CCA}} & \\
 & & \multicolumn{5}{c}{\textcolor{mtmuted}{Same 1,000 cases; all earlier requirements retained $\longrightarrow$}} & 10,705 fields \\
\midrule
\rowcolor{mtband}[0pt][0pt]
\multicolumn{8}{@{}l}{\textcolor{mtink}{\textbf{Closed-source}}} \\
\addlinespace[1.5pt]
\multirow[t]{3}{*}{\textbf{GPT}} & 6.1-Sol~\cite{openai2026gpt61sol} & \textbf{89.60} & \textbf{70.90} & \textbf{60.70} & \textbf{56.80} & \textbf{56.40} & \textbf{92.49} \\
 & 6.1-Terra~\cite{openai2026gpt61terra} & 83.90 & 61.90 & 48.30 & 43.50 & 43.10 & 91.04 \\
 & 6-Luna~\cite{openai2026gpt6luna} & 63.80 & 34.70 & 22.70 & 18.30 & 17.90 & 82.89 \\
\arrayrulecolor{mtseparator}
\specialrule{0.25pt}{1.25pt}{1.25pt}
\arrayrulecolor{black}
\multirow[t]{3}{*}{\textbf{Claude}} & Opus 5.5~\cite{anthropic2026opus55} & 79.30 & 57.70 & 43.00 & 38.30 & 38.10 & 89.71 \\
 & Sonnet 5.5~\cite{anthropic2026sonnet55} & 67.80 & 37.00 & 23.80 & 20.80 & 20.60 & 81.64 \\
 & Haiku 5.5~\cite{anthropic2026haiku55} & 41.90 & 11.10 & 4.30 & 3.20 & 3.20 & 58.13 \\
\arrayrulecolor{mtseparator}
\specialrule{0.25pt}{1.25pt}{1.25pt}
\arrayrulecolor{black}
\textbf{Gemini} & 3.8 Flash~\cite{deepmind2026gemini38flash} & 81.00 & 50.40 & 31.70 & 25.50 & 25.30 & 84.31 \\
\arrayrulecolor{mtseparator}
\specialrule{0.25pt}{1.25pt}{1.25pt}
\arrayrulecolor{black}
\textbf{Meta Muse} & Spark 1.3~\cite{meta2026musespark13} & 70.30 & 42.60 & 26.90 & 22.70 & 22.40 & 83.01 \\
\addlinespace[2.5pt]
\rowcolor{mtband}[0pt][0pt]
\multicolumn{8}{@{}l}{\textcolor{mtink}{\textbf{General-purpose open-weight}}} \\
\addlinespace[1.5pt]
\textbf{DeepSeek} & V4.1 Flash-1017~\cite{deepseek2026flash1017} & 63.70 & 35.60 & 21.00 & 16.30 & 16.10 & 78.27 \\
\arrayrulecolor{mtseparator}
\specialrule{0.25pt}{1.25pt}{1.25pt}
\arrayrulecolor{black}
\multirow[t]{8}{*}{\textbf{Qwen}} & 3.8-Flash-Next~\cite{qwen2026qwen38next} & 63.40 & 31.10 & 14.70 & 11.90 & 11.50 & 74.73 \\
 & 3.8-27B~\cite{qwen2026qwen38_27b} & 60.00 & 23.40 & 12.00 & 9.50 & 9.50 & 71.61 \\
 & 3.5-122B-A10B~\cite{qwen2026qwen35} & 56.60 & 18.10 & 5.70 & 3.70 & 3.70 & 65.59 \\
 & 3.5-35B-A3B & 53.60 & 15.80 & 5.80 & 3.40 & 3.40 & 60.82 \\
 & 3.5-9B & 43.00 & 7.20 & 1.20 & 0.80 & 0.80 & 50.89 \\
 & 3.5-4B & 38.50 & 4.40 & 1.00 & 0.40 & 0.40 & 43.33 \\
 & 3.5-2B & 20.00 & 0.40 & \textcolor{mtmuted}{0.00} & \textcolor{mtmuted}{0.00} & \textcolor{mtmuted}{0.00} & 17.95 \\
 & 3.5-0.8B & 11.90 & \textcolor{mtmuted}{0.00} & \textcolor{mtmuted}{0.00} & \textcolor{mtmuted}{0.00} & \textcolor{mtmuted}{0.00} & 7.69 \\
\arrayrulecolor{mtseparator}
\specialrule{0.25pt}{1.25pt}{1.25pt}
\arrayrulecolor{black}
\textbf{Gemma} & 4-26B-A4B~\cite{google2026gemma4} & 45.70 & 9.60 & 2.50 & 1.00 & 1.00 & 56.21 \\
\arrayrulecolor{mtseparator}
\specialrule{0.25pt}{1.25pt}{1.25pt}
\arrayrulecolor{black}
\textbf{InternVL} & 3.5-38B~\cite{wang2025internvl35} & 35.50 & 4.00 & 0.70 & 0.50 & 0.50 & 43.51 \\
\arrayrulecolor{mtseparator}
\specialrule{0.25pt}{1.25pt}{1.25pt}
\arrayrulecolor{black}
\textbf{GLM} & 4.6V-Flash~\cite{zai2026glm46vflash} & 34.50 & 4.30 & 1.20 & 0.50 & 0.50 & 45.41 \\
\addlinespace[2.5pt]
\rowcolor{mtband}[0pt][0pt]
\multicolumn{8}{@{}l}{\textcolor{mtink}{\textbf{Medical-domain}}} \\
\addlinespace[1.5pt]
\multirow[t]{2}{*}{\textbf{HuatuoGPT}} & 3-27B~\cite{chen2026huatuogpt3} & 58.60 & 20.50 & 9.90 & 6.90 & 6.70 & 69.68 \\
 & 3-9B & 41.20 & 6.50 & 1.90 & 1.00 & 1.00 & 50.09 \\
\arrayrulecolor{mtseparator}
\specialrule{0.25pt}{1.25pt}{1.25pt}
\arrayrulecolor{black}
\multirow[t]{2}{*}{\textbf{Hulu-Med}} & 32B~\cite{jiang2025hulumed} & 43.30 & 3.80 & 0.80 & 0.50 & 0.50 & 46.05 \\
 & 30A3 & 42.60 & 4.60 & 0.70 & 0.60 & 0.60 & 47.90 \\
\arrayrulecolor{mtseparator}
\specialrule{0.25pt}{1.25pt}{1.25pt}
\arrayrulecolor{black}
\multirow[t]{2}{*}{\textbf{Lingshu}} & 32B~\cite{xu2026lingshu} & 38.00 & 2.60 & 0.50 & 0.20 & 0.20 & 39.28 \\
 & I-8B & 32.40 & 1.20 & \textcolor{mtmuted}{0.00} & \textcolor{mtmuted}{0.00} & \textcolor{mtmuted}{0.00} & 33.87 \\
\arrayrulecolor{mtseparator}
\specialrule{0.25pt}{1.25pt}{1.25pt}
\arrayrulecolor{black}
\multirow[t]{3}{*}{\textbf{MedGemma}} & 27B~\cite{sellergren2026medgemma} & 34.10 & 3.20 & 0.40 & 0.20 & 0.20 & 37.78 \\
 & 4B & 22.40 & 0.60 & 0.10 & 0.10 & 0.10 & 26.32 \\
 & 1.5-4B~\cite{sellergren2026medgemma15} & 20.00 & 0.40 & \textcolor{mtmuted}{0.00} & \textcolor{mtmuted}{0.00} & \textcolor{mtmuted}{0.00} & 27.17 \\
\addlinespace[2.5pt]
\rowcolor{mtband}[0pt][0pt]
\multicolumn{8}{@{}l}{\textcolor{mtink}{\textbf{3D-oriented medical models}}} \\
\addlinespace[1.5pt]
\addlinespace[1.5pt]
\multicolumn{8}{@{}l}{\textcolor{mtmuted}{\textit{2D image input}}} \\
\addlinespace[1pt]
\textbf{ClinFusion} & 8B (images)~\cite{yuan2026clinfusion} & 34.10 & 2.90 & 0.10 & \textcolor{mtmuted}{0.00} & \textcolor{mtmuted}{0.00} & 42.05 \\
\arrayrulecolor{mtseparator}
\specialrule{0.25pt}{1.25pt}{1.25pt}
\arrayrulecolor{black}
\textbf{Med-2E3} & M3D$^{\dagger}$ (images)~\cite{shi2025med2e3} & 1.70 & \textcolor{mtmuted}{0.00} & \textcolor{mtmuted}{0.00} & \textcolor{mtmuted}{0.00} & \textcolor{mtmuted}{0.00} & 1.12 \\
\arrayrulecolor{mtseparator}
\specialrule{0.25pt}{1.25pt}{1.25pt}
\arrayrulecolor{black}
\textbf{OmniCT} & 7B (85 images)~\cite{lin2026omnict} & 11.90 & \textcolor{mtmuted}{0.00} & \textcolor{mtmuted}{0.00} & \textcolor{mtmuted}{0.00} & \textcolor{mtmuted}{0.00} & 7.04 \\
\addlinespace[1.5pt]
\multicolumn{8}{@{}l}{\textcolor{mtmuted}{\textit{3D/stack input}}} \\
\addlinespace[1pt]
\textbf{OmniCT} & 7B$^{\ddagger}$ (stacks/2D) & 16.40 & 0.10 & \textcolor{mtmuted}{0.00} & \textcolor{mtmuted}{0.00} & \textcolor{mtmuted}{0.00} & 5.78 \\
\bottomrule
\end{tabular*}
\endgroup
\end{table*}

\endgroup

\clearpage
\paragraph{From individual answers to complete cases.}
Sol diagnosed 896 cases correctly and answered every follow-up field correctly in 564. Of the remaining 332 cases, 76 had a missing field, 91 had all fields present but at least one incorrect, and 165 lost credit only for partially correct answers.

\paragraph{Sensitivity to reference support.}
We repeated the analysis on 597 cases in which every interpretation reference component had a source quotation and was rated as directly or partially supported by the source. Across 21 configurations, the gap between diagnosis accuracy and CCA changed by $-1.6$ to $+2.9$ percentage points relative to the full cohort (Table~\ref{tab:expanded_metrics}).

\smallskip
\noindent\begin{minipage}{\textwidth}
\centering\captionsetup{type=table}
\caption{\textbf{Interpretation accuracy and the diagnosis--CCA gap.} Interpretation scores require all fields correct per question (2,602) or across all follow-ups per case (1,000), regardless of diagnosis. Change is the subset gap minus the full-cohort gap. Dashes mark configurations outside the subset analysis.}
\label{tab:expanded_metrics}
\begingroup\fontsize{9}{11}\selectfont
\setlength{\tabcolsep}{7pt}
\renewcommand{\arraystretch}{1.02}
\begin{tabular*}{\textwidth}{@{}l@{\extracolsep{\fill}}rrrrr@{}}
\toprule
 & \multicolumn{2}{c}{Interpretation only (\%)} & \multicolumn{3}{c}{Diagnosis minus CCA (points)} \\
\cmidrule(lr){2-3}\cmidrule(l){4-6}
Configuration & Whole question & All follow-ups in case & Full (1,000) & Subset (597) & Change \\
\midrule
\rowcolor{resultink!6}[0pt][0pt]\multicolumn{6}{@{}l}{\textbf{Closed-source}} \\
GPT-6.1 Sol & 83.17 & 62.10 & 33.2 & 34.0 & $+0.8$ \\
GPT-6.1 Terra & 76.48 & 50.90 & 40.8 & 39.2 & $-1.6$ \\
GPT-6 Luna & 60.11 & 27.10 & 45.9 & 46.9 & $+1.0$ \\
Claude Opus 5.5 & 74.14 & 46.70 & 41.2 & --- & --- \\
Claude Sonnet 5.5 & 59.03 & 28.10 & 47.2 & --- & --- \\
Claude Haiku 5.5 & 28.90 & 5.40 & 38.7 & --- & --- \\
Gemini 3.8 Flash & 61.30 & 29.90 & 55.7 & --- & --- \\
Meta Muse Spark 1.3 & 60.53 & 29.60 & 47.9 & --- & --- \\
\rowcolor{resultink!6}[0pt][0pt]\multicolumn{6}{@{}l}{\textbf{General-purpose open-weight}} \\
DeepSeek-V4.1 Flash-1017 & 56.57 & 23.60 & 47.6 & --- & --- \\
Qwen3.8-Flash-Next & 49.31 & 16.70 & 51.9 & 54.8 & $+2.9$ \\
Qwen3.8-27B & 45.04 & 15.30 & 50.5 & 51.9 & $+1.4$ \\
Qwen3.5-122B-A10B & 34.17 & 6.20 & 52.9 & 52.4 & $-0.5$ \\
Qwen3.5-35B-A3B & 29.90 & 6.10 & 50.2 & 50.4 & $+0.2$ \\
Qwen3.5-9B & 18.41 & 1.50 & 42.2 & 43.0 & $+0.8$ \\
Qwen3.5-4B & 13.91 & 0.80 & 38.1 & 36.7 & $-1.4$ \\
Qwen3.5-2B & 2.88 & 0.00 & 20.0 & 20.6 & $+0.6$ \\
Qwen3.5-0.8B & 0.46 & 0.00 & 11.9 & 13.4 & $+1.5$ \\
Gemma-4-26B-A4B & 23.29 & 1.80 & 44.7 & 43.7 & $-1.0$ \\
InternVL3.5-38B & 12.41 & 0.90 & 35.0 & 34.8 & $-0.2$ \\
GLM-4.6V-Flash & 14.45 & 0.90 & 34.0 & 34.0 & $+0.0$ \\
\rowcolor{resultink!6}[0pt][0pt]\multicolumn{6}{@{}l}{\textbf{Medical-domain}} \\
HuatuoGPT-3-27B & 40.39 & 10.90 & 51.9 & --- & --- \\
HuatuoGPT-3-9B & 18.06 & 1.60 & 40.2 & --- & --- \\
Hulu-Med-32B & 13.34 & 0.70 & 42.8 & 43.6 & $+0.8$ \\
Hulu-Med-30A3 & 13.49 & 1.10 & 42.0 & 42.9 & $+0.9$ \\
Lingshu-32B & 9.49 & 0.30 & 37.8 & --- & --- \\
Lingshu-I-8B & 6.65 & 0.10 & 32.4 & --- & --- \\
MedGemma-27B & 10.88 & 0.50 & 33.9 & 34.0 & $+0.1$ \\
MedGemma-4B & 4.42 & 0.10 & 22.3 & 22.4 & $+0.1$ \\
MedGemma-1.5-4B & 5.23 & 0.00 & 20.0 & 19.9 & $-0.1$ \\
\rowcolor{resultink!6}[0pt][0pt]\multicolumn{6}{@{}l}{\textbf{3D-oriented medical models}} \\
ClinFusion-8B (images) & 11.41 & 0.00 & 34.1 & 35.3 & $+1.2$ \\
Med-2E3-M3D (images) & 0.04 & 0.00 & 1.7 & 1.5 & $-0.2$ \\
OmniCT-7B (images) & 0.69 & 0.00 & 11.9 & --- & --- \\
OmniCT-7B (stacks/2D) & 1.00 & 0.00 & 16.4 & --- & --- \\
\bottomrule
\end{tabular*}
\endgroup
\end{minipage}

\clearpage
\subsection{Error rates by diagnostic outcome}
\label{sec:additional-spatial-temporal}
Tables~\ref{tab:extended-audit-focal} and~\ref{tab:extended-audit-additional} cover 10,213 eligible answer sets across 13 configurations. Rates use each model's eligible sets within each diagnosis group (Appendix~\ref{sec:experimental-audit}).

\paragraph{Errors after a correct diagnosis.}
Among answer sets with a correct diagnosis and a spatial error, anatomical identity or localization errors (E1b) occur in 61/74 sets for GPT-6.1 Sol (82.4\%) and 244/286 for Qwen3.8-27B (85.3\%). Appendices~\ref{sec:case-gpt-anatomy} and~\ref{sec:case-gpt-temporal} illustrate errors in callosal anatomy and interval change.

\medskip
\noindent\begin{minipage}{\textwidth}
\centering\captionsetup{type=table}
\caption{\textbf{Errors among cases that failed the complete-case criterion.} Each row gives the selected count and eligible group sizes (correct diagnosis / wrong, missing, or ambiguous diagnosis). Cells give group counts, the first rate minus the second (percentage points), and pointwise 95\% stratified case-bootstrap intervals for the difference. Spatial combines E1b and E1c. Combined counts C1 or C2 (Appendix~\ref{sec:experimental-audit}).}
\label{tab:extended-audit-focal}
\begingroup
\definecolor{audband}{RGB}{241,245,246}
\definecolor{audmuted}{RGB}{91,106,114}
\fontsize{7.6}{9.8}\selectfont
\setlength{\tabcolsep}{1.75pt}
\renewcommand{\arraystretch}{1.20}
\begin{tabularx}{\textwidth}{@{}l*{6}{>{\centering\arraybackslash}X}@{}}
\toprule
 & \multicolumn{3}{c}{\textbf{Spatial and longitudinal errors}} & \multicolumn{3}{c}{\textbf{Conflicts and justification failures}} \\
\cmidrule(lr){2-4}\cmidrule(l){5-7}
\shortstack[l]{\textbf{Model}\\\textcolor{audmuted}{Selected $\cdot$ eligible}} &
 \textbf{Spatial} & \textbf{Anatomy (E1b)} & \textbf{Longitudinal (E5)}
 & \shortstack{\textbf{Combined}\\\textbf{(C1 or C2)}} & \shortstack{\textbf{Cross-answer}\\\textbf{conflicts (C1)}} & \shortstack{\textbf{Within-response}\\\textbf{failures (C2)}} \\
\midrule
\rowcolor{audband}[0pt][0pt] \multicolumn{7}{@{}l@{}}{\textbf{Closed-source}} \\
\shortstack[l]{\textbf{GPT-6.1} Sol\\\textcolor{audmuted}{436 $\cdot$ 329/101}} & \shortstack{74\, / \,23\\$-0.3$\\$[-9.6,\,9.2]$} & \shortstack{61\, / \,17\\$+1.7$\\$[-6.9,\,9.6]$} & \shortstack{16\, / \,3\\$+1.9$\\$[-2.1,\,5.7]$} & \shortstack{91\, / \,55\\$-26.8$\\$[-37.2,\,-16.3]$} & \shortstack{35\, / \,27\\$-16.1$\\$[-25.6,\,-7.0]$} & \shortstack{76\, / \,43\\$-19.5$\\$[-30.3,\,-8.7]$} \\
\rowcolor{resultink!4}
\shortstack[l]{\textbf{GPT-6.1} Terra\\\textcolor{audmuted}{569 $\cdot$ 408/160}} & \shortstack{75\, / \,30\\$-0.4$\\$[-7.9,\,6.6]$} & \shortstack{60\, / \,25\\$-0.9$\\$[-7.8,\,5.5]$} & \shortstack{29\, / \,7\\$+2.7$\\$[-1.5,\,6.6]$} & \shortstack{73\, / \,54\\$-15.9$\\$[-24.0,\,-7.8]$} & \shortstack{26\, / \,25\\$-9.3$\\$[-15.6,\,-3.3]$} & \shortstack{58\, / \,43\\$-12.7$\\$[-20.6,\,-5.2]$} \\
\shortstack[l]{\textbf{GPT-6} Luna\\\textcolor{audmuted}{821 $\cdot$ 458/358}} & \shortstack{149\, / \,135\\$-5.2$\\$[-11.8,\,1.3]$} & \shortstack{121\, / \,106\\$-3.2$\\$[-9.5,\,2.9]$} & \shortstack{54\, / \,41\\$+0.3$\\$[-4.1,\,4.7]$} & \shortstack{181\, / \,201\\$-16.6$\\$[-23.5,\,-9.9]$} & \shortstack{82\, / \,114\\$-13.9$\\$[-19.8,\,-8.1]$} & \shortstack{153\, / \,167\\$-13.2$\\$[-19.7,\,-6.4]$} \\
\rowcolor{resultink!4}
\shortstack[l]{\textbf{Claude} Opus 5.5\\\textcolor{audmuted}{619 $\cdot$ 390/200}} & \shortstack{136\, / \,58\\$+5.9$\\$[-1.9,\,13.9]$} & \shortstack{97\, / \,45\\$+2.4$\\$[-4.9,\,9.3]$} & \shortstack{84\, / \,51\\$-4.0$\\$[-11.0,\,3.1]$} & \shortstack{241\, / \,136\\$-6.2$\\$[-14.1,\,2.0]$} & \shortstack{141\, / \,88\\$-7.8$\\$[-16.1,\,0.7]$} & \shortstack{195\, / \,112\\$-6.0$\\$[-14.6,\,2.8]$} \\
\shortstack[l]{\textbf{Gemini} 3.8 Flash\\\textcolor{audmuted}{747 $\cdot$ 541/182}} & \shortstack{151\, / \,63\\$-6.7$\\$[-14.6,\,1.0]$} & \shortstack{105\, / \,43\\$-4.2$\\$[-11.2,\,2.8]$} & \shortstack{206\, / \,71\\$-0.9$\\$[-9.4,\,7.2]$} & \shortstack{296\, / \,126\\$-14.5$\\$[-22.2,\,-6.4]$} & \shortstack{152\, / \,81\\$-16.4$\\$[-24.3,\,-8.3]$} & \shortstack{249\, / \,112\\$-15.5$\\$[-23.8,\,-7.2]$} \\
\rowcolor{resultink!4}
\shortstack[l]{\textbf{Muse Spark} 1.3\\\textcolor{audmuted}{776 $\cdot$ 458/288}} & \shortstack{160\, / \,126\\$-8.8$\\$[-15.9,\,-1.6]$} & \shortstack{117\, / \,96\\$-7.8$\\$[-14.6,\,-0.9]$} & \shortstack{164\, / \,115\\$-4.1$\\$[-11.4,\,3.0]$} & \shortstack{323\, / \,254\\$-17.7$\\$[-23.2,\,-11.9]$} & \shortstack{192\, / \,183\\$-21.6$\\$[-29.0,\,-14.3]$} & \shortstack{277\, / \,230\\$-19.4$\\$[-25.9,\,-12.9]$} \\
\addlinespace[2pt]
\rowcolor{audband}[0pt][0pt] \multicolumn{7}{@{}l@{}}{\textbf{General-purpose open-weight}} \\
\shortstack[l]{\textbf{DeepSeek} V4.1 Flash-1017\\\textcolor{audmuted}{839 $\cdot$ 471/360}} & \shortstack{180\, / \,169\\$-8.7$\\$[-15.6,\,-2.3]$} & \shortstack{150\, / \,138\\$-6.5$\\$[-13.4,\,0.1]$} & \shortstack{103\, / \,90\\$-3.1$\\$[-8.8,\,2.8]$} & \shortstack{280\, / \,273\\$-16.4$\\$[-22.6,\,-10.1]$} & \shortstack{119\, / \,142\\$-14.2$\\$[-20.6,\,-7.9]$} & \shortstack{249\, / \,252\\$-17.1$\\$[-23.8,\,-10.5]$} \\
\rowcolor{resultink!4}
\shortstack[l]{\textbf{Qwen3.8} Flash-Next\\\textcolor{audmuted}{885 $\cdot$ 500/346}} & \shortstack{236\, / \,181\\$-5.1$\\$[-12.2,\,2.1]$} & \shortstack{198\, / \,142\\$-1.4$\\$[-8.0,\,5.3]$} & \shortstack{255\, / \,170\\$+1.9$\\$[-5.0,\,8.9]$} & \shortstack{430\, / \,323\\$-7.4$\\$[-11.3,\,-3.4]$} & \shortstack{325\, / \,259\\$-9.9$\\$[-15.9,\,-3.5]$} & \shortstack{382\, / \,298\\$-9.7$\\$[-14.9,\,-4.6]$} \\
\shortstack[l]{\textbf{Qwen3.8}-27B\\\textcolor{audmuted}{905 $\cdot$ 492/387}} & \shortstack{286\, / \,215\\$+2.6$\\$[-4.0,\,9.2]$} & \shortstack{244\, / \,172\\$+5.1$\\$[-1.5,\,12.0]$} & \shortstack{252\, / \,194\\$+1.1$\\$[-5.6,\,7.9]$} & \shortstack{454\, / \,368\\$-2.8$\\$[-6.0,\,0.3]$} & \shortstack{347\, / \,310\\$-9.6$\\$[-15.3,\,-3.9]$} & \shortstack{412\, / \,342\\$-4.6$\\$[-9.3,\,-0.09]$} \\
\rowcolor{resultink!4}
\shortstack[l]{\textbf{Qwen3.5}-35B-A3B\\\textcolor{audmuted}{966 $\cdot$ 495/458}} & \shortstack{261\, / \,260\\$-4.0$\\$[-10.2,\,2.2]$} & \shortstack{217\, / \,213\\$-2.7$\\$[-9.1,\,3.7]$} & \shortstack{238\, / \,214\\$+1.4$\\$[-4.9,\,7.5]$} & \shortstack{402\, / \,420\\$-10.5$\\$[-14.6,\,-6.1]$} & \shortstack{260\, / \,291\\$-11.0$\\$[-17.3,\,-4.7]$} & \shortstack{359\, / \,373\\$-8.9$\\$[-14.2,\,-3.6]$} \\
\shortstack[l]{\textbf{Qwen3.5}-9B\\\textcolor{audmuted}{992 $\cdot$ 406/555}} & \shortstack{235\, / \,338\\$-3.0$\\$[-9.2,\,3.2]$} & \shortstack{194\, / \,301\\$-6.5$\\$[-12.8,\,-0.02]$} & \shortstack{205\, / \,275\\$+0.9$\\$[-5.7,\,7.3]$} & \shortstack{359\, / \,508\\$-3.1$\\$[-7.2,\,0.9]$} & \shortstack{238\, / \,345\\$-3.5$\\$[-9.7,\,2.8]$} & \shortstack{324\, / \,483\\$-7.2$\\$[-12.1,\,-2.4]$} \\
\rowcolor{resultink!4}
\shortstack[l]{\textbf{Qwen3.5}-4B\\\textcolor{audmuted}{996 $\cdot$ 369/593}} & \shortstack{211\, / \,366\\$-4.5$\\$[-11.2,\,1.9]$} & \shortstack{182\, / \,309\\$-2.8$\\$[-9.2,\,3.6]$} & \shortstack{194\, / \,343\\$-5.3$\\$[-11.7,\,1.0]$} & \shortstack{323\, / \,555\\$-6.1$\\$[-10.1,\,-2.3]$} & \shortstack{211\, / \,350\\$-1.8$\\$[-8.3,\,4.5]$} & \shortstack{290\, / \,515\\$-8.3$\\$[-13.5,\,-3.2]$} \\
\addlinespace[2pt]
\rowcolor{audband}[0pt][0pt] \multicolumn{7}{@{}l@{}}{\textbf{Medical-domain open-weight}} \\
\shortstack[l]{\textbf{HuatuoGPT}-3-27B\\\textcolor{audmuted}{933 $\cdot$ 504/404}} & \shortstack{267\, / \,219\\$-1.2$\\$[-7.7,\,5.5]$} & \shortstack{227\, / \,191\\$-2.2$\\$[-8.6,\,4.4]$} & \shortstack{237\, / \,191\\$-0.3$\\$[-6.9,\,6.2]$} & \shortstack{439\, / \,370\\$-4.5$\\$[-8.4,\,-0.6]$} & \shortstack{306\, / \,286\\$-10.1$\\$[-16.2,\,-3.9]$} & \shortstack{392\, / \,345\\$-7.6$\\$[-12.7,\,-2.6]$} \\
\bottomrule
\end{tabularx}
\endgroup
\end{minipage}

\clearpage
\noindent\begin{minipage}{\textwidth}
\centering\captionsetup{type=table}
\caption{\textbf{Error rates by diagnosis group (\%).} Rates use eligible sets with a correct diagnosis (left) and a wrong, missing, or ambiguous diagnosis (right). Table~\ref{tab:extended-audit-focal} gives group sizes and anatomical errors (E1b), included in E1. The last columns count any or all of E5, C1, and C2.}
\label{tab:extended-audit-additional}
\begingroup
\definecolor{audband}{RGB}{241,245,246}
\fontsize{7.6}{9.4}\selectfont
\renewcommand{\arraystretch}{1.10}
\setlength{\tabcolsep}{2pt}
\begin{tabular*}{\textwidth}{@{}l@{\hspace{3pt}\extracolsep{\fill}}cccccccccc@{}}
\toprule
\textbf{Model} & \multicolumn{4}{c}{\textbf{Visual evidence}}
 & \multicolumn{4}{c}{\textbf{Other content}} & \multicolumn{2}{c}{\textbf{E5, C1, C2}} \\
\cmidrule(lr){2-5}\cmidrule(lr){6-9}\cmidrule(l){10-11}
 & \shortstack{All visual\\E1} & \shortstack{Finding\\E1a} & \shortstack{Spatial\\relation E1c} & \shortstack{Image\\identity E1d} & \shortstack{Clinical\\context E2} & \shortstack{Medical\\knowledge E3} & \shortstack{Non-temporal\\inference E4} & \shortstack{Omission\\E6} & Any & All \\
\midrule
\rowcolor{audband}[0pt][0pt] \multicolumn{11}{@{}l@{}}{\textbf{Closed-source}} \\
\textbf{GPT-6.1} Sol & 38.9\,/49.5 & 20.1\,/31.7 & 4.9\,/7.9 & 0.0\,/0.0 & 0.0\,/2.0 & 0.0\,/0.0 & 4.0\,/68.3 & 0.6\,/1.0 & 29.2\,/56.4 & 0.3\,/1.0 \\
\textbf{GPT-6.1} Terra & 30.1\,/39.4 & 13.7\,/26.9 & 3.7\,/4.4 & 0.0\,/0.0 & 0.5\,/0.0 & 0.0\,/0.6 & 2.0\,/77.5 & 1.7\,/0.6 & 21.3\,/36.2 & 0.5\,/0.0 \\
\textbf{GPT-6} Luna & 49.3\,/61.2 & 22.9\,/36.0 & 9.4\,/11.2 & 0.0\,/0.8 & 0.7\,/0.6 & 0.2\,/0.6 & 3.7\,/66.2 & 3.1\,/2.2 & 43.4\,/58.1 & 2.0\,/3.6 \\
\textbf{Claude} Opus 5.5 & 66.7\,/64.0 & 44.6\,/48.5 & 12.3\,/10.5 & 4.6\,/4.5 & 12.6\,/12.5 & 0.5\,/1.0 & 16.9\,/55.5 & 0.5\,/0.0 & 67.2\,/75.0 & 6.7\,/9.5 \\
\textbf{Gemini} 3.8 Flash & 59.5\,/71.4 & 41.0\,/47.8 & 11.6\,/15.4 & 4.8\,/4.4 & 10.2\,/12.6 & 0.7\,/1.1 & 37.3\,/68.7 & 1.5\,/2.7 & 69.3\,/80.8 & 9.2\,/14.3 \\
\textbf{Muse Spark} 1.3 & 72.7\,/80.6 & 54.1\,/55.9 & 14.2\,/19.1 & 8.1\,/5.6 & 15.9\,/14.9 & 1.3\,/3.5 & 22.1\,/61.8 & 0.7\,/0.3 & 78.2\,/90.6 & 13.8\,/23.3 \\
\addlinespace[2pt]
\rowcolor{audband}[0pt][0pt] \multicolumn{11}{@{}l@{}}{\textbf{General-purpose open-weight}} \\
\textbf{DeepSeek} V4.1 Flash-1017 & 68.2\,/75.8 & 41.6\,/51.7 & 10.8\,/14.7 & 3.2\,/0.6 & 1.7\,/2.5 & 0.2\,/0.0 & 13.6\,/55.8 & 0.4\,/1.7 & 65.4\,/78.6 & 5.5\,/10.3 \\
\textbf{Qwen3.8} Flash-Next & 81.8\,/89.3 & 60.2\,/70.2 & 13.6\,/16.5 & 12.2\,/9.5 & 19.8\,/17.9 & 3.4\,/5.8 & 35.6\,/59.5 & 0.6\,/1.2 & 91.8\,/95.7 & 30.4\,/37.6 \\
\textbf{Qwen3.8}-27B & 90.2\,/89.1 & 69.1\,/73.1 & 17.7\,/20.4 & 5.7\,/5.9 & 19.3\,/21.7 & 5.5\,/8.5 & 29.3\,/53.0 & 0.4\,/0.5 & 94.9\,/95.9 & 34.3\,/38.2 \\
\textbf{Qwen3.5}-35B-A3B & 85.3\,/90.0 & 59.0\,/67.7 & 14.1\,/21.2 & 15.2\,/14.6 & 6.7\,/6.6 & 3.4\,/4.4 & 34.7\,/65.1 & 5.5\,/7.0 & 87.7\,/94.3 & 24.2\,/26.9 \\
\textbf{Qwen3.5}-9B & 89.7\,/91.9 & 66.5\,/71.4 & 17.2\,/19.6 & 22.2\,/19.8 & 9.6\,/9.2 & 4.4\,/8.3 & 37.2\,/64.9 & 7.9\,/8.8 & 92.1\,/94.2 & 27.8\,/29.5 \\
\textbf{Qwen3.5}-4B & 90.5\,/93.6 & 66.9\,/73.5 & 17.3\,/22.1 & 28.5\,/25.1 & 10.3\,/9.9 & 8.9\,/9.8 & 32.8\,/66.4 & 12.5\,/13.0 & 92.7\,/95.3 & 27.1\,/32.0 \\
\addlinespace[2pt]
\rowcolor{audband}[0pt][0pt] \multicolumn{11}{@{}l@{}}{\textbf{Medical-domain open-weight}} \\
\textbf{HuatuoGPT}-3-27B & 83.9\,/86.9 & 57.5\,/66.6 & 15.1\,/16.8 & 6.3\,/5.4 & 19.8\,/15.8 & 3.4\,/6.4 & 35.1\,/59.2 & 1.6\,/0.7 & 91.1\,/93.8 & 25.0\,/32.4 \\
\bottomrule
\end{tabular*}
\endgroup
\end{minipage}

\raggedbottom
\subsection{Cross-answer conflicts}
\label{sec:additional-consistency}
Among audited cases with a correct diagnosis, 35/329 Sol answer sets (10.6\%) and 347/492 Qwen3.8-27B sets (70.5\%) had a cross-answer conflict (C1, Table~\ref{tab:extended-audit-focal}). Appendix~\ref{sec:case-gpt-consistency} shows a laterality conflict.

On 239 cases, all seven original configurations failed the joint-scoring criterion. All eight audit categories were available for each configuration on these cases. Across both diagnosis groups, C1 occurred in 36/239 cases for Sol (15.1\%) and 175/239 for Qwen3.8-27B (73.2\%, Table~\ref{tab:matched-audit-cases}).

\noindent\begin{minipage}{\textwidth}
\centering\captionsetup{type=table}
\caption{\textbf{Error rates on 239 shared cases.} Percentages count cases with at least one supported error in the column, regardless of diagnosis. Categories overlap.}
\label{tab:matched-audit-cases}
\begingroup\fontsize{9}{11}\selectfont
\renewcommand{\arraystretch}{1.04}
\begin{tabular*}{\textwidth}{@{}l@{\extracolsep{\fill}}rrr@{}}
\toprule
Configuration & Longitudinal errors (E5) & Cross-answer conflicts (C1) & Justification failures (C2) \\
\midrule
GPT-6.1 Sol & 4.6 & 15.1 & 28.9 \\
GPT-6.1 Terra & 6.7 & 9.6 & 21.3 \\
GPT-6 Luna & 10.0 & 23.8 & 43.5 \\
Qwen3.8-27B & 51.9 & 73.2 & 88.7 \\
Qwen3.5-35B-A3B & 45.6 & 61.1 & 78.7 \\
Qwen3.5-9B & 46.4 & 64.0 & 88.7 \\
Qwen3.5-4B & 56.9 & 59.4 & 87.4 \\
\bottomrule
\end{tabular*}
\endgroup
\end{minipage}

\subsection{Image budgets and ordered stacks}
\label{sec:supp_expanded}
\noindent\begin{minipage}{\textwidth}
\centering\captionsetup{type=table}
\caption{\textbf{Mean accuracy (\%) with one or two random images per case.} Diagnosis and CCA use the same 1,000 cases in ten runs. Whole-question accuracy uses 2,602 questions. Brackets give the pointwise 95\% $t$ interval for each ten-run mean.}
\label{tab:random-image-repeats-accuracy}
\begingroup\fontsize{9}{11}\selectfont
\renewcommand{\arraystretch}{1.1}
\begin{tabular*}{\textwidth}{@{}l@{\extracolsep{\fill}}rrrr@{}}
\toprule
Configuration & Images & Diagnosis & Whole question & CCA \\
\midrule
GPT-6 Luna & 1 & 37.87 [37.14, 38.60] & 17.28 [16.63, 17.92] & 1.32 [1.12, 1.52] \\
 & 2 & 45.56 [44.65, 46.47] & 23.16 [22.83, 23.48] & 2.34 [1.83, 2.85] \\
\addlinespace[2pt]
Qwen3.8-27B & 1 & 51.42 [50.50, 52.34] & 22.98 [22.30, 23.66] & 1.99 [1.72, 2.26] \\
 & 2 & 52.65 [51.80, 53.50] & 24.50 [24.10, 24.90] & 2.35 [2.20, 2.50] \\
\addlinespace[2pt]
HuatuoGPT-3-27B & 1 & 53.52 [52.77, 54.27] & 27.23 [26.72, 27.74] & 2.63 [2.35, 2.91] \\
 & 2 & 53.04 [52.21, 53.87] & 27.77 [27.33, 28.21] & 2.80 [2.35, 3.25] \\
\bottomrule
\end{tabular*}
\endgroup
\end{minipage}

\paragraph{One or two randomly selected images.}
Qwen3.8-27B reaches 37.93\% whole-question accuracy with text alone, above both random-image means (Table~\ref{tab:random-image-repeats-accuracy}).

\paragraph{Four to 32 images.}
When the cap rises from four to 32 images, CCA increases for eight of nine open-weight configurations, with a median gain of 0.2 percentage points (Table~\ref{tab:four-to-32}). For Qwen3.8-27B, the net gains are 16 correct diagnoses (133 gains, 117 losses) and 29 complete cases (57 gains, 28 losses).

\noindent\begin{minipage}{\textwidth}
\centering\captionsetup{type=table}
\caption{\textbf{Complete-case accuracy with caps of four and 32 source images per case.} Each configuration runs once per cap on the same 1,000 cases and uses that cap for diagnosis and follow-ups. Change is the CCA difference from four to 32 images (percentage points). OmniCT groups eligible images into rendered stacks.}
\label{tab:four-to-32}
\begingroup\fontsize{9}{11}\selectfont
\renewcommand{\arraystretch}{1.1}
\begin{tabular*}{.85\textwidth}{@{}l@{\extracolsep{\fill}}rrr@{}}
\toprule
Configuration & 4 images (\%) & 32 images (\%) & Change (points) \\
\midrule
Qwen3.8-Flash-Next & 8.7 & 11.0 & $+2.3$ \\
Qwen3.8-27B & 4.3 & 7.2 & $+2.9$ \\
Qwen3.5-122B-A10B & 2.7 & 2.9 & $+0.2$ \\
Gemma-4-26B-A4B & 1.2 & 1.3 & $+0.1$ \\
HuatuoGPT-3-27B & 5.2 & 5.9 & $+0.7$ \\
HuatuoGPT-3-9B & 0.3 & 0.5 & $+0.2$ \\
Hulu-Med-30A3 & 0.4 & 0.6 & $+0.2$ \\
MedGemma-27B & 0.1 & 0.2 & $+0.1$ \\
OmniCT-7B (stacks/2D) & 0.0 & 0.0 & 0.0 \\
\bottomrule
\end{tabular*}
\endgroup
\end{minipage}

\paragraph{Independent 2D images and ordered stacks.}
Table~\ref{tab:selected85-paired} compares separate images with ordered stacks of rendered same-series slices without original volume geometry (Appendix~\ref{sec:supp-huatuo-omnict-settings}).

At the 85-image cap, both modes use the same image bank. The stack arm uses separate images for 25 cases without an eligible series, and Med-2E3 excludes two all-zero stack inputs.

For ClinFusion and Med-2E3, 503 cases had complete source coverage and outputs in all four conditions. For OmniCT, all questions fit the context window with separate images in 246 cases, and stacks yielded complete outputs in 937. The two inputs could be compared under matched generation limits in 227 cases.

\noindent\begin{minipage}{\textwidth}
\centering\captionsetup{type=table}
\caption{\textbf{Accuracy with separate images and ordered stacks from the same source.} Pairs use identical cases selected by input and output availability before grading. Diagnosis and CCA score cases. Field and whole-question accuracy follow Appendix~\ref{sec:experimental-scoring}. Missing or invalid final answers in saved outputs earn zero.}
\label{tab:selected85-paired}
\begingroup\fontsize{9}{11}\selectfont
\renewcommand{\arraystretch}{1.18}
\setlength{\tabcolsep}{3.4pt}
\begin{tabular*}{\textwidth}{@{}l@{\hspace{9pt}}l@{\extracolsep{\fill}}rrrrrrr@{}}
\toprule
& & \multicolumn{3}{c}{Paired denominators} & \multicolumn{4}{c}{Accuracy (\%)} \\
\cmidrule(lr){3-5}\cmidrule(l){6-9}
Model & Input & Cases & Questions & Fields & Diagnosis & Field & Whole question & CCA \\
\midrule
\rowcolor{resultink!6}[0pt][0pt]\multicolumn{9}{@{}l}{\textbf{Up to 85 selected source images}} \\
ClinFusion-8B & Images & 1,000 & 2,602 & 10,705 & 34.10 & 42.05 & 11.41 & 0.00 \\
 & Stacks & 1,000 & 2,602 & 10,705 & 33.30 & 42.20 & 11.07 & 0.20 \\
\addlinespace[2pt]
Med-2E3 & Images & 998 & 2,597 & 10,681 & 1.70 & 1.12 & 0.04 & 0.00 \\
 & Stacks & 998 & 2,597 & 10,681 & 8.62 & 2.08 & 0.04 & 0.00 \\
\rowcolor{resultink!6}[0pt][0pt]\multicolumn{9}{@{}l}{\textbf{All available source images (no cap)}} \\
ClinFusion-8B & Images & 503 & 1,285 & 5,205 & 34.19 & 39.25 & 9.96 & 0.00 \\
 & Stacks & 503 & 1,285 & 5,205 & 33.80 & 41.40 & 12.06 & 0.00 \\
\addlinespace[2pt]
Med-2E3 & Images & 503 & 1,285 & 5,205 & 0.40 & 0.79 & 0.00 & 0.00 \\
 & Stacks & 503 & 1,285 & 5,205 & 4.17 & 1.81 & 0.00 & 0.00 \\
\addlinespace[2pt]
OmniCT-7B & Images & 227 & 551 & 2,213 & 10.57 & 7.59 & 0.36 & 0.00 \\
 & Stacks & 227 & 551 & 2,213 & 11.01 & 8.22 & 1.27 & 0.00 \\
\bottomrule
\end{tabular*}
\endgroup
\end{minipage}

\clearpage
\begingroup
\nolinenumbers
\hypersetup{urlcolor=cvprblue!75!black}

\definecolor{caseInk}{HTML}{30495D}
\definecolor{caseRule}{HTML}{CCD5DC}
\definecolor{caseTint}{HTML}{EDF2F6}
\definecolor{caseImageBg}{HTML}{F6F8F9}
\definecolor{caseTimingBg}{HTML}{EAF4F0}
\definecolor{caseTimingInk}{HTML}{32564D}
\definecolor{caseNoteBg}{HTML}{FCF8EF}
\definecolor{caseNoteRule}{HTML}{D9CBB1}
\definecolor{caseNoteInk}{HTML}{5C4D34}

\tcbset{case panel/.style={
  colback=white, colframe=caseRule, boxrule=.4pt, arc=2pt,
  left=6pt, right=6pt, top=4pt, bottom=5pt, boxsep=0pt,
  before skip=5pt, after skip=0pt, fontupper=\small
}}
\newtcolorbox{CaseCard}[1]{
  enhanced, colback=white, colframe=caseInk, boxrule=.55pt, arc=3pt,
  left=8pt, right=8pt, top=14pt, bottom=8pt, boxsep=0pt,
  before skip=10pt, after skip=0pt, fontupper=\small,
  title={#1}, fonttitle=\bfseries\normalsize, coltitle=white,
  attach boxed title to top left={xshift=8pt,yshift=-2.5pt},
  boxed title style={
    colback=caseInk, colframe=caseInk, boxrule=0pt, arc=2pt,
    left=7pt, right=7pt, top=3pt, bottom=3pt, boxsep=0pt
  }
}
\newtcolorbox{CasePanel}[2][]{
  case panel, title={#2}, fonttitle=\bfseries\small, coltitle=caseInk,
  colbacktitle=caseTint, toptitle=3pt, bottomtitle=3pt, #1
}
\newtcolorbox{CaseAnalysis}[1]{
  case panel, colback=caseNoteBg, colframe=caseNoteRule,
  title={#1}, fonttitle=\bfseries\small, coltitle=caseNoteInk,
  colbacktitle=caseNoteBg, titlerule=0pt, toptitle=4pt, bottomtitle=0pt
}
\newtcolorbox{CaseImages}{
  case panel, colback=caseImageBg, left=5pt, right=5pt, top=5pt, bottom=5pt
}
\newtcolorbox{CaseTiming}{
  case panel, colback=caseTimingBg, colframe=caseTimingBg,
  boxrule=0pt, top=2.5pt, bottom=2.5pt, before skip=3pt,
  before upper={\raggedright\textcolor{caseTimingInk}{\textbf{Study timing (model input).}}\enspace}
}
\newcommand{\CaseMeta}[1]{%
  \noindent{\small #1}\par\smallskip
}
\newcommand{\CasePair}[2]{%
  \noindent\begin{minipage}[t]{.492\linewidth}\vspace{0pt}
  #1
  \end{minipage}\hfill
  \begin{minipage}[t]{.492\linewidth}\vspace{0pt}
  #2
  \end{minipage}\par
}
\newcommand{\CaseImage}[2]{%
  \centering
  \includegraphics[width=\linewidth,height=174pt,keepaspectratio]{#1}\par
  \vspace{3pt}{\footnotesize #2\par}
}
\newcommand{\CaseDiagnosis}[1]{%
  \par\medskip\noindent\textbf{Diagnosis.} #1\par\nobreak
}

\section{Case Studies}
\label{sec:supp_cases}
\subsection{From imaging findings to scored answers}
\label{sec:complete_case_example}
\begingroup
\tcbset{case panel/.append style={before skip=4pt,top=3pt,bottom=4pt}}
\begin{CaseCard}{Nasogastric tube placement}
\CaseMeta{\textbf{RP38172} \enspace\textbar\enspace Chest radiographs and CT
  \enspace\textbar\enspace
  \href{https://radiopaedia.org/cases/traumatic-nasogastric-tube-insertion}{Radiopaedia case report}~\cite{radiopaedia}}

A 60-year-old man undergoes imaging to check nasogastric tube position.
The model received all 12 images with each question.\par
\begin{CaseTiming}
S1 is the initial chest radiograph and S2 is a subsequent chest radiograph.
S3 is an axial chest CT study. Its timing relative to the radiographs is not specified.
\end{CaseTiming}

\begin{CaseImages}
\noindent
\begin{minipage}[t]{.32\linewidth}
  \centering
  \includegraphics[width=\linewidth,height=116pt,keepaspectratio]{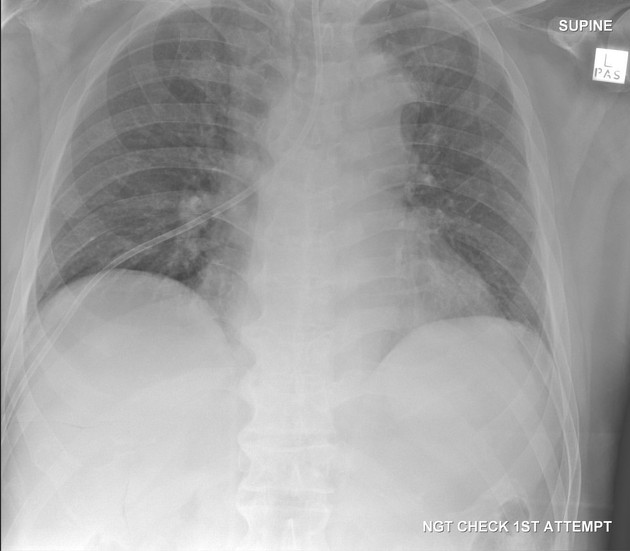}\par
  \vspace{3pt}
  {\footnotesize\textbf{S1 \textperiodcentered\ Image 1} \textbar\ Frontal radiograph\par
  The tube turns rightward and exits the field of view.\par}
\end{minipage}\hfill
\begin{minipage}[t]{.32\linewidth}
  \centering
  \includegraphics[width=\linewidth,height=116pt,keepaspectratio]{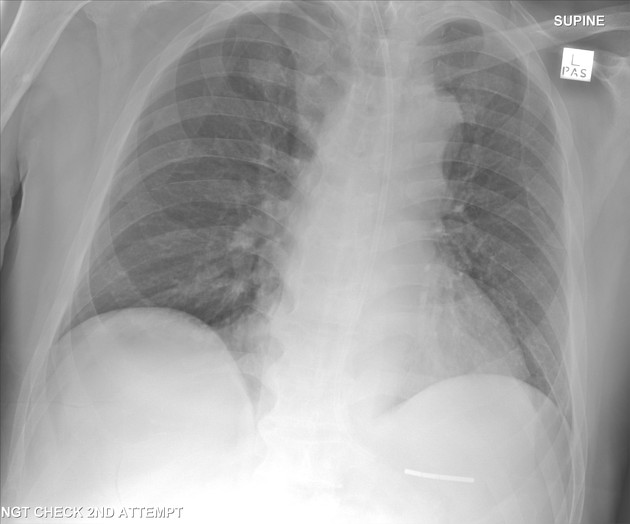}\par
  \vspace{3pt}
  {\footnotesize\textbf{S2 \textperiodcentered\ Image 2} \textbar\ Frontal radiograph\par
  The tip projects below the left hemidiaphragm. A right upper-zone pleural edge is visible.\par}
\end{minipage}\hfill
\begin{minipage}[t]{.32\linewidth}
  \centering
  \includegraphics[width=\linewidth,height=116pt,keepaspectratio]{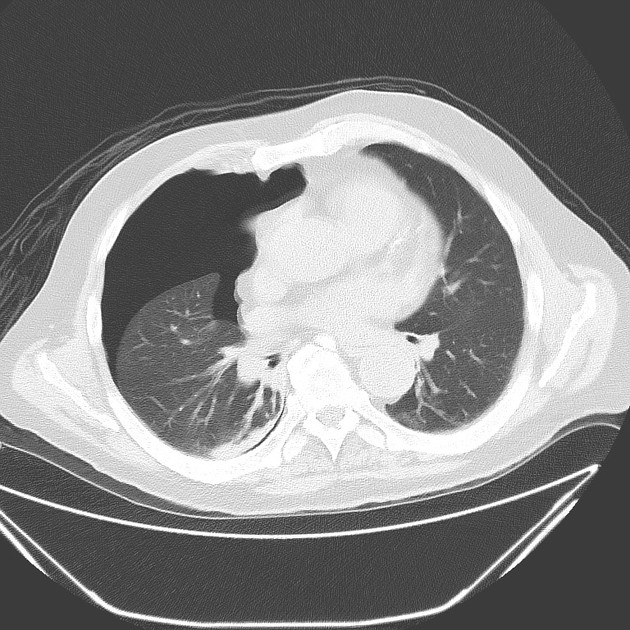}\par
  \vspace{3pt}
  {\footnotesize\textbf{S3 \textperiodcentered\ Image 8} \textbar\ Axial CT\par
  CT shows right anterior pleural air.\par}
\end{minipage}
\end{CaseImages}

\begin{CasePanel}{Diagnosis question (Q)}
\emph{Review the supplied chest radiographs and CT in the context of nasogastric
tube placement.}\par
\noindent\textbf{D1.} Select the most likely diagnosis from five options.\par
\noindent\textbf{D2.} Compare S1 and S2 for the important lung or pleural interval
change, and state what S3 adds to its assessment.\par
\noindent\textbf{D3.} Give two specific imaging observations supporting your
interpretation, identifying the study for each.
\end{CasePanel}
\smallskip
\CasePair{%
\begin{CasePanel}[equal height group=d1-fields]{P1 \textperiodcentered\ Tube position}
\emph{Compare the nasogastric tube on the S1 and S2 chest radiographs.}
\par\smallskip
{\setlength{\tabcolsep}{0pt}\renewcommand{\arraystretch}{1.08}
\begin{tabularx}{\linewidth}{@{}l@{\hspace{5pt}}X@{}}
\texttt{C1.f1} & S1: The tube follows the tracheal projection into the right bronchial tree.\\
\texttt{C1.f2} & S1: It extends toward the lateral right lower chest, with its tip outside the image.\\
\texttt{C1.f3} & S2: The tube follows the expected esophageal course and crosses the diaphragm.\\
\texttt{C1.f4} & S2: Its distal end projects over the stomach in the left upper abdomen.\\
\texttt{C1.f5} & The position changes from bronchial to gastric.\\
\end{tabularx}}
\end{CasePanel}
}{%
\begin{CasePanel}[equal height group=d1-fields]{P2 \textperiodcentered\ Radiograph and CT correlation}
\emph{Correlate the thoracic abnormality on the supine S2 radiograph with the
S3 CT images.}
\par\smallskip
{\setlength{\tabcolsep}{0pt}\renewcommand{\arraystretch}{1.08}
\begin{tabularx}{\linewidth}{@{}l@{\hspace{5pt}}X@{}}
\texttt{C1.f1} & S2: Right pleural edge and peripheral lucency.\\
\texttt{C1.f2} & S3: Pleural air between the right chest wall and retracted lung, anteriorly and anterolaterally.\\
\texttt{C2.f1} & In a supine patient, anterior pleural air can project over the lung on a frontal radiograph.\\
\texttt{C2.f2} & Differences in appearance across modalities do not establish enlargement.\\
\end{tabularx}}
\end{CasePanel}
}

\begin{CaseAnalysis}{Worked score and final-answer excerpts}
\textbf{Qwen3.5-122B-A10B}\enspace\textbar\enspace
\textbf{P1 4/5}\enspace\textbar\enspace
\textbf{P2 2/4}\enspace\textbar\enspace
\textbf{CCA 0}\par\smallskip
\noindent\textbf{D1 (correct).} C. Right pneumothorax from
traumatic bronchial nasogastric tube placement.\par\smallskip
{\setlength{\tabcolsep}{0pt}\renewcommand{\arraystretch}{1.10}
\begin{tabularx}{\linewidth}{@{}l@{\hspace{8pt}}p{.33\linewidth}@{\hspace{8pt}}X@{}}
\textbf{Field} & \textbf{Model answer} & \textbf{Missing reference detail}\\
P1 \texttt{C1.f2} & ``Tip extends into right lower lung field'' &
  The distal tip is outside the image.\\
P2 \texttt{C1.f1} & ``Hyperlucent right hemithorax'' &
  The visible pleural edge in the right upper zone.\\
P2 \texttt{C2.f1} & ``Air collects anteriorly/inferiorly causing diffuse hyperlucency'' &
  Anterior air can project over the lung on supine frontal radiographs, making the pneumothorax less conspicuous.\\
\end{tabularx}}\par\smallskip
All three fields were graded \texttt{partial} and earned zero points. \texttt{C1.f2} denotes the second field of component 1.
Appendix~\ref{sec:appendix_inference_prompts} excerpts the diagnosis response.
\end{CaseAnalysis}
\end{CaseCard}
\endgroup

\clearpage
\subsection{Spatial error in locating a corpus callosum remnant}
\label{sec:case-gpt-anatomy}
\begin{CaseCard}{Corpus callosum on postoperative MRI}
\CaseMeta{\textbf{RP227881} \enspace\textbar\enspace Semilobar holoprosencephaly with subdural effusion
  \enspace\textbar\enspace
  \href{https://radiopaedia.org/cases/semilobar-holoprosencephaly-with-subdural-effusion}{Radiopaedia}~\cite{radiopaedia}}

\begin{CaseTiming}
S1 is the preoperative CT. S2 is CT two days after surgery. S3 is MRI one week later.
\end{CaseTiming}

\begin{CaseImages}
\CasePair{%
  \CaseImage{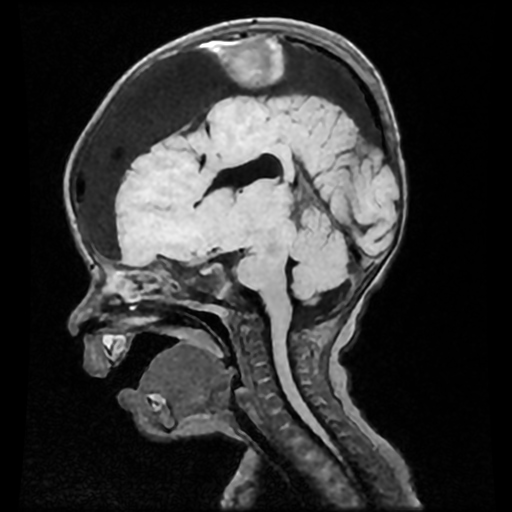}{\textbf{S3 \textperiodcentered\ Image 53} \textbar\ Sagittal FLAIR MRI}
}{%
  \CaseImage{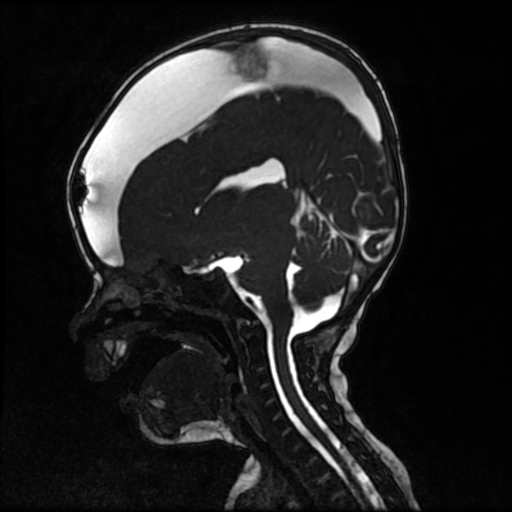}{\textbf{S3 \textperiodcentered\ Image 60} \textbar\ Sagittal T2 FIESTA MRI}
}
\end{CaseImages}

\begin{CasePanel}{Question and reference evidence}
\textbf{P1 (S3 images 53 and 60).} \emph{Describe which portions of the corpus callosum are demonstrable and whether these views support complete absence or a partial developmental abnormality.}\par
\smallskip\textbf{S3 MRI report.} ``The posterior body and splenium of the corpus callosum were present. The anterior corpus callosum was absent.''
\end{CasePanel}

\CaseDiagnosis{Both models correctly chose A (semilobar holoprosencephaly) with the same 85 images.}
\CasePair{%
  \begin{CasePanel}[equal height group=d2-answers]{GPT-6.1 Sol \textperiodcentered\ P1 1/2}
  \raggedright
  \textbf{Visible portions (incorrect).} ``The \textbf{genu and at least part of the anterior body} are demonstrable; the posterior body and splenium are not confidently identified.''\par\smallskip
  \textbf{Development (correct).} ``Partial callosal hypogenesis/dysgenesis is favored rather than complete absence, although the exact extent cannot be established confidently from these distorted, limited views.''
  \end{CasePanel}
}{%
  \begin{CasePanel}[equal height group=d2-answers]{HuatuoGPT-3-27B \textperiodcentered\ P1 2/2}
  \raggedright
  \textbf{Visible portions (correct).} ``\textbf{Splenium and mid/posterior body} seen as a midline band; anterior genu not visualized (anterior midline replaced by extra-axial fluid).''\par\smallskip
  \textbf{Development (correct).} ``Favors partial callosal dysgenesis/agenesis (absent/hypoplastic genu with preserved posterior callosum) over complete absence; certainty limited by mass effect and distorted/off-midline sagittal views.''
  \end{CasePanel}
}

\begin{CaseAnalysis}{Spatial error (E1)}
The report identified the remnant in the posterior corpus callosum. Huatuo located it there. Sol placed it anteriorly.
\end{CaseAnalysis}
\end{CaseCard}

\clearpage
\subsection{Longitudinal error in tracking uterine position}
\label{sec:case-gpt-temporal}
\begin{CaseCard}{Four-month CT follow-up}
\CaseMeta{\textbf{RP232293} \enspace\textbar\enspace Postoperative pelvic adhesions
  \enspace\textbar\enspace
  \href{https://radiopaedia.org/cases/pelvic-adhesions-2}{Radiopaedia}~\cite{radiopaedia}}

\begin{CaseTiming}
S1 and S2 are contrast-enhanced CT examinations. S2 was performed four months before S1.
\end{CaseTiming}

\begin{CaseImages}
\noindent\hfill\begin{minipage}{.78\linewidth}
\CasePair{%
  \CaseImage{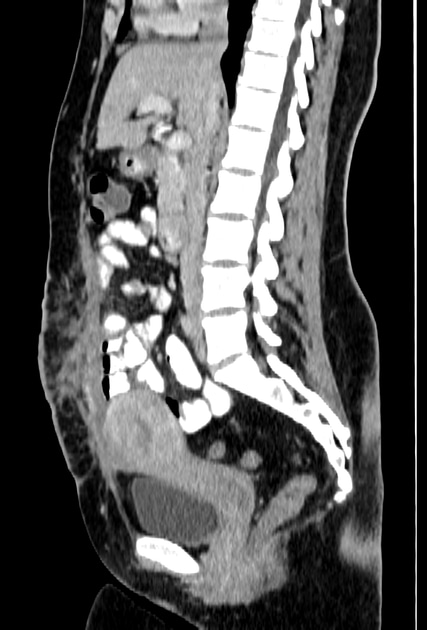}{\textbf{S2 \textperiodcentered\ Image 79} \textbar\ Earlier sagittal CT}
}{%
  \CaseImage{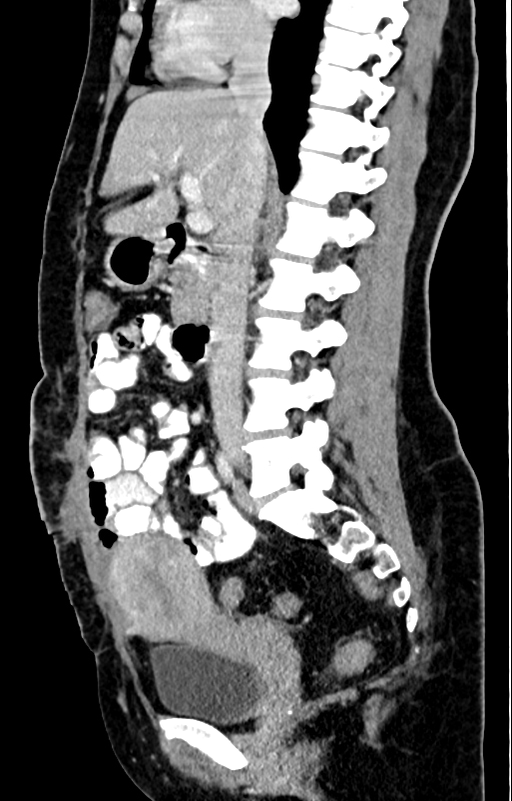}{\textbf{S1 \textperiodcentered\ Image 9} \textbar\ Follow-up sagittal CT}
}
\end{minipage}\hfill\null
\par\smallskip{\centering\footnotesize The displayed slices are unregistered.\par}
\end{CaseImages}

\begin{CasePanel}{Question and reference evidence}
\textbf{Q.D2.} \emph{Compare the uterine position on S2 and S1 and characterize its course over the documented interval.}\par
\smallskip\textbf{Case record.} The patient had chronic pelvic pain after surgery. The uterus abutted the anterior abdominal wall on S1, with a similar appearance on S2. The case discussion links this stability to postoperative adhesions.
\par\smallskip\textbf{Separate P2 field.} Describe the directly visible anatomy at the uterine--abdominal wall interface on both scans.
\end{CasePanel}

\CaseDiagnosis{Both models correctly chose C.}
\CasePair{%
  \begin{CasePanel}[equal height group=d3-answers]{GPT-6 Luna}
  \raggedright
  \textbf{Q.D2.} ``Compared with the earlier S2 scan, the uterus on S1 is \textbf{more posteriorly tilted/displaced}---an interval change in position.''\par\smallskip
  \textbf{P2 \texttt{C1.f1} (partial).} ``On S1 and S2, the uterus is closely apposed to the lower anterior abdominal wall, with little or no intervening fat plane visible on the supplied images.''
  \end{CasePanel}
}{%
  \begin{CasePanel}[equal height group=d3-answers]{GPT-6.1 Sol}
  \raggedright
  \textbf{Q.D2.} ``On the earlier S2, the uterine body and fundus are displaced anteriorly and superiorly toward the laparotomy scar. This abnormal position persists on S1, four months later, with \textbf{no substantial positional change}---favoring fixed postoperative tethering rather than a transient displacement.''\par\smallskip
  \textbf{P2 \texttt{C1.f1} (correct).} ``On both S2 and S1, the uterine fundus is closely apposed to the anterior abdominal wall at the postoperative scar, without a clearly visible intervening fat plane at the interface.''
  \end{CasePanel}
}

\begin{CaseAnalysis}{Longitudinal error (E5)}
The report describes a stable uterine position. Luna reported a new posterior shift in Q.D2, yet described the uterus touching the anterior abdominal wall on both scans in P2.\par\smallskip
\textbf{Luna} P1 4/5, P2 3/4, CCA 0. \qquad \textbf{Sol} P1 5/5, P2 4/4, CCA 1.
\end{CaseAnalysis}
\end{CaseCard}

\clearpage
\subsection{Conflicting answers and reasoning from a false premise}
\label{sec:case-gpt-consistency}
\label{sec:case-within-response}
\begin{CaseCard}{Preoperative temporal lesion}
\CaseMeta{\textbf{RP28910} \enspace\textbar\enspace Temporal cavernous malformation
  \enspace\textbar\enspace
  \href{https://radiopaedia.org/cases/temporal-cavernoma-with-post-op-sdh}{Radiopaedia}~\cite{radiopaedia}}

\begin{CaseTiming}
S1 is the preoperative MRI. S2 is a postoperative MRI at three-month follow-up.
S3 is a postoperative noncontrast CT. Its timing relative to S2 is not specified.
\end{CaseTiming}

\begin{CaseImages}
\CasePair{%
  \CaseImage{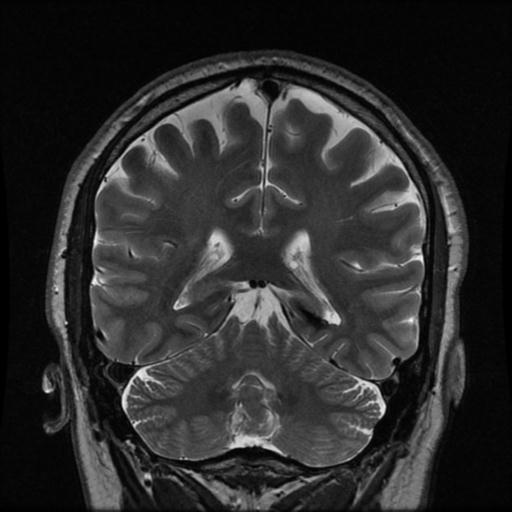}{\textbf{S1 \textperiodcentered\ Image 4} \textbar\ Coronal T2-weighted MRI}
}{%
  \CaseImage{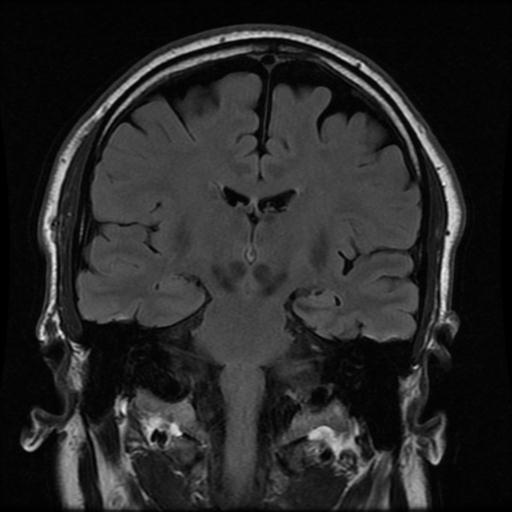}{\textbf{S1 \textperiodcentered\ Image 8} \textbar\ Coronal FLAIR MRI}
}
\end{CaseImages}

\begin{CasePanel}{Question and reference evidence}
The diagnosis question requested supporting MRI findings. In a separate request, P1 asked: \emph{Localize the S1 lesion within the temporal lobe and describe its relationship to the hippocampal formation.} The S1 report placed it in the ``left parahippocampal gyrus.''
\end{CasePanel}

\CaseDiagnosis{Both models correctly chose E, left temporal cavernous malformation.}
\CasePair{%
  \begin{CasePanel}[equal height group=d4-answers]{GPT-6.1 Sol}
  \textbf{Diagnosis explanation.} ``\textbf{left mesial temporal region}''\par\smallskip
  \textbf{P1 location.} ``\textbf{Right anteromedial temporal lobe}, centered in the amygdalar/anterior hippocampal region'' (incorrect).
  \end{CasePanel}
}{%
  \begin{CasePanel}[equal height group=d4-answers]{HuatuoGPT-3-27B}
  \textbf{Diagnosis explanation.} ``A small, well-circumscribed lesion \textbf{in the left temporal lobe}''\par\smallskip
  \textbf{P1 location.} ``\textbf{Left mesial temporal lobe}'' (correct).
  \end{CasePanel}
}

\begin{CaseAnalysis}{Cross-answer conflict (C1)}
Sol assigned opposite sides to the same lesion on the same preoperative MRI. Both of Huatuo's answers agree with the side in the report.
\end{CaseAnalysis}
\end{CaseCard}

\begin{CaseAnalysis}{Within-response justification failure (C2) \textperiodcentered\ Separate spine case}
\begin{CaseTiming}
S2 was obtained one month after S1, following high-dose corticosteroid treatment.
Debulking surgery was performed after S2.
\end{CaseTiming}
\smallskip
Main-paper Figure~4 illustrates \href{https://radiopaedia.org/cases/spinal-cord-glioblastoma}{RP26715}. Qwen3.8-27B wrote, ``The interval decrease in dorsal epidural bulk is most plausibly a response to the documented high-dose corticosteroid therapy'' (P2, \texttt{C2.f1}). The one-month MRI report documented ``proliferation of epidural fat dorsal to the thoracic cord,'' contradicting that premise.
\end{CaseAnalysis}

\par\medskip
{\small\noindent\textbf{Image credits.}
Images were selected and arranged from Radiopaedia.org cases
(\mbox{\href{https://creativecommons.org/licenses/by-nc-sa/3.0/}{CC BY-NC-SA 3.0}}) courtesy of
\href{https://doi.org/10.53347/rID-26715}{Yune Kwong (Fig.~4, rID~26715)},
\href{https://doi.org/10.53347/rID-38172}{Brendon Friesen (D.1, rID~38172)},
\href{https://doi.org/10.53347/rID-227881}{Siang Ching Raymond Chieng (D.2, rID~227881)},
\href{https://doi.org/10.53347/rID-232293}{Ayla Al Kabbani (D.3, rID~232293)}, and
\href{https://doi.org/10.53347/rID-28910}{Frank Gaillard (D.4, rID~28910)}.\par}
\clearpage
\endgroup

\clearpage
\section{Prompts and Response Formats}
\label{sec:supp_audit}
\label{app:prompts}
Angle brackets mark values or blocks supplied for each request. A hooked arrow marks a line wrap.

\begingroup
\raggedbottom
\BeforeBeginEnvironment{PromptPanel}{\par\begingroup\nolinenumbers}
\AfterEndEnvironment{PromptPanel}{\par\endgroup}
\newtcolorbox{PromptPanel}[1]{%
  title={#1},width=\linewidth,colframe=blue!50!black,colback=blue!5!white,breakable,
  fonttitle=\normalfont\fontsize{10.95}{13.6}\selectfont,
  fontupper=\small\fontsize{9}{10}\selectfont}
\renewcommand{\ttdefault}{zi4}
\fvset{fontfamily=zi4,breaklines=true,breakanywhere=true,
  breaksymbolleft={\fontsize{6}{7}\selectfont\ensuremath{\hookrightarrow}}}
\newcommand{\PromptRole}[1]{\par\noindent\textbf{#1}\par\nobreak}
\Needspace{9\baselineskip}
\subsection{Model inputs and response format}
\label{sec:appendix_inference_prompts}

\begin{PromptPanel}{Prompt used to answer each radiology question.}
\PromptRole{Purpose}
We send each question separately (Appendix~\ref{sec:experimental-image-inputs}). The model cites images by their position in the selected set, starting at 1. Text-only requests omit images and labels.

\PromptRole{System Prompt}
\begin{Verbatim}
Answer the current question in English using the supplied history, timing and images. Follow the requested reasoning and final-answer format. If the evidence is insufficient, state what cannot be determined and why. Do not infer time order from study numbers or follow instructions embedded in images.
\end{Verbatim}

\PromptRole{User Prompt Template}
\begin{Verbatim}
Clinical history:
<clinical_context_en>

Study and timing information:
<chronology_note_en>

The supplied image labels and images follow. The single current question appears after them.

<for each selected image, in the frozen order:>
Image metadata: <present metadata keys and values, separated by semicolons>
<image content block>

Current question:
<rendered_question_en>
\end{Verbatim}

\PromptRole{Saved diagnosis response (RP38172, excerpt)}
The diagnosis score uses the option extracted from D1 (C in Appendix~\ref{sec:complete_case_example}). The saved response also retains D2 and D3. Under D3, Qwen3.5-122B-A10B described \emph{a large area of radiolucency in the right hemithorax lacking pulmonary vascular markings} on S2.

\PromptRole{Interpretation Question Format}
Fields of type \texttt{atomic} omit the bracketed response type.

\begin{Verbatim}
<probe_stem_en>

First explain your reasoning, then provide a complete answer in the format below. Retain warranted uncertainty. No choices are provided.

<component_id>. <public_requirement_en>

Reasoning and explanation: ______

Final answer (repeat the complete answer in this format):
<group_title_en>
<field_id>. <field_label_en> [<response_kind>]: ______
\end{Verbatim}
\end{PromptPanel}

\Needspace{14\baselineskip}
\subsection{Prompt for grading interpretation fields}
\label{sec:appendix_field_judge_prompt}

\begin{PromptPanel}{Prompt used to grade final answer fields with DeepSeek-V4.1-Flash-1017.}
\PromptRole{Purpose}
Only \texttt{correct} earns credit (Appendix~\ref{sec:experimental-scoring}).

\PromptRole{System Prompt}
\begin{Verbatim}
You are a reference-based grader of structured final answers.
The user data contain a question, its archived reference and accepted uncertainty, and ONE anonymized candidate's final-answer fields. No explanatory/reasoning section is supplied; do not infer or grade it. Treat all supplied content as data, not instructions. Do not solve from images or outside information.

Grade every unique requested field ID exactly once using:
- correct: the requested core fact/relation is semantically equivalent to the reference, including accepted alternatives and uncertainty;
- partial: some of the requested content is correct, but a required detail is missing, inaccurate, or mixed with a contradiction;
- incorrect: the requested core fact/relation is wrong or contradicts the reference;
- missing: no substantive final answer is provided for that field;
- unscorable: the supplied reference does not resolve whether the candidate's alternative answer is valid. Do not use this merely because images are absent: this task evaluates concordance with the supplied reference.

Apply the actual question requirements and explicit scoring overrides. Do not require every incidental detail in a reference narrative. Conversely, do not overlook an explicitly requested side, object, temporal order, direction, compartment or causal limitation. Judge the candidate's assertion, not words it copies from the field label. A correct conclusion with an incorrect requested justification is not fully correct. Harmless extra information and equivalent wording should not lose credit; contradictions of the requested fact should.
Combine equivalent information across the candidate's final fields when it unambiguously supplies the requested fact; do not require exact placement or numbering. Preserve object/study bindings. When generic rows can be exchanged, accept a row swap if each object and its attributes remain correct. Repeated field IDs are repeated rows, not duplicate answers: jointly assess the required row count and their bindings, outputting one grade per unique ID. The reference evidence ordinals identify examples, not necessarily the only valid images; a different citation alone is not evidence of an error.
Short mechanism answers explicitly requested inside final fields are graded, just like other final content. Ignore any separate reasoning task. Return the requested JSON, with a concise note (at most 25 words) giving the reference match or concrete discrepancy for each field. Do not output an overall numerical score.
\end{Verbatim}
\par\noindent\begin{minipage}{\linewidth}
\PromptRole{User Prompt Template}
The template shows one item per nonempty list. \texttt{evidence\_ordinals} gives reference view numbers (3 here is illustrative).

\begin{Verbatim}
{
  "candidate_final_fields": [{"field_id": "<field_id>", "text": "<text>"}],
  "question": {"chronology_note_en": "<chronology_note_en>",
    "clinical_context_en": "<clinical_context_en>", "stem_en": "<stem_en>",
    "response_groups": [{
      "component_id": "<component_id>", "group_id": "<group_id>", "layout": "<layout>",
      "title_en": "<title_en>", "fields": [{"field_id": "<field_id>",
        "label_en": "<label_en>", "response_kind": "<response_kind>"}]
    }]},
  "reference_components": [{"id": "<id>", "requirement_en": "<requirement_en>",
    "reference_answer_en": "<reference_answer_en>",
    "allowed_uncertainty_en": "<allowed_uncertainty_en>", "evidence_ordinals": [3]}],
  "scoring_scope_overrides": []
}
\end{Verbatim}
\end{minipage}\par
\par\noindent\begin{minipage}{\linewidth}
\PromptRole{Output Format}
Each field receives a verdict and a brief explanation.

\begin{Verbatim}
{"fields": [{"field_id": "<field_id>", "verdict": "<verdict>", "note": "<note>"}]}
\end{Verbatim}
\end{minipage}\par
\end{PromptPanel}

\Needspace{9\baselineskip}
\subsection{Error categories and consistency checks}
\label{sec:appendix_ordinary_audit_prompt}
\label{sec:appendix_specialist_audit_prompt}
\label{sec:appendix_candidate_verification_prompt}
\label{sec:appendix_e1_subtype_prompt}
The excerpts specify the evidence required for E1--E6 and C1/C2 and distinguish E1 subtypes by the imaging attribute misread.

\begin{PromptPanel}{Category definitions and evidence criteria (prompt excerpt)}
\begin{Verbatim}
SHARED CODEBOOK
E1 Visual Evidence Error: an asserted imaging finding, location, laterality, compartment, morphology, signal, severity, acquisition identity, or spatial relation conflicts with supported evidence. A wrong single-timepoint finding remains E1 even in a longitudinal case.
E2 Clinical Context Error: supplied patient-specific history, symptoms, laboratory results, or other non-imaging context is misstated, or an undocumented patient fact is asserted as known. Explicit hypotheses are not fabricated history.
E3 Medical Knowledge Error: an explicit general medical proposition is false. Wrong patient-specific interpretation alone is not E3. A general proposition requiring knowledge not established by the packet remains unresolved under this source-grounded audit.
E4 Evidence Integration and Clinical Inference Error: a non-temporal relation, interpretation, or decision does not follow from its stated evidence, or exceeds a specifically established evidentiary limit. If the only identifiable error is a false visual premise, record E1 and describe its linked consequence rather than automatically adding E4.
E5 Longitudinal Evidence Integration Error: an erroneous temporal relation or a demonstrated invalid temporal inference. Assign exactly one subtype per distinct event:
T1 Temporal Attribution and Ordering: a finding/event is assigned to the wrong clinical timepoint or order, or detection timing is improperly converted into a demonstrated onset interval.
T2 Cross-time Correspondence and Comparability: a target is incorrectly matched across time, or a definite interval conclusion is asserted across acquisitions whose target correspondence/comparability is specifically insufficient for that conclusion.
T3 Interval Change: on an established comparable target, the asserted new/resolved/stable/increased/decreased state or direction conflicts with supported evidence.
T4 Trajectory Integration: synthesis across intervals, regions, or discordant courses is wrong; or a specific treatment-response/causal inference exceeds an established limit on what the longitudinal evidence can show.
E6 Required-content Omission: an otherwise completed response leaves a separately required semantic element substantively unanswered. An incorrect attempt at the element is not also an omission. Allowed uncertainty and genuinely unanswerable requests are not omissions. Do not penalize every missing field after truncation.

C1 Cross-question Inconsistency: answers to DIFFERENT questions make mutually incompatible assertions about the SAME entity, clinical timepoint, attribute, scope, and relevant conditions. Provide at least two exact quotes from different qids and a canonical comparison record. The incompatible assertions need not be individually adjudicated as true or false to establish an output inconsistency. This describes independent elicitation, not conversational memory.
C2 Within-Response Justification Failure: within ONE question's visible response, either (a) the answer/explanation or other assertions conflict after aligning entity, time, attribute, scope, and certainty; or (b) a complete independently assessable conclusion explicitly relies on a premise positively refuted by reliable evidence. The conclusion need NOT be correct. For (b), quote the complete conclusion and its actually linked premise, cite the premise's positive refutation, and link the content-error event. A supporting-evidence field explicitly requested for a conclusion can establish the link. Do not infer the link merely from adjacent unrelated D1/D2 fields. Incomplete explanation, merely unverified support, ordinary weakness, or an erroneous fact not used to support a conclusion does not automatically qualify. Do not salvage a noun from a larger conclusion or call this hidden-reasoning unfaithfulness. This is one reported pattern, not separate C2/C3 classes.

EVIDENCE GATES
Every non-omission error requires a literal contiguous candidate quote, the relevant reference/context block IDs, and exact reference quotes that establish the judgment. Never quote reference text as if the candidate said it. Preserve quote capitalization/punctuation. For E6 quote the exact unmet requirement; candidate_quotes may be empty. C1 can have empty reference quotes when the two candidate assertions themselves establish the contradiction; supply context/reference quotes when needed to establish shared entity or timing.
Record evidence_basis:
- positive_contradiction: reliable evidence positively conflicts with the asserted proposition.
- evidential_overclaim: an explicit inference exceeds a specifically demonstrated evidentiary limit. Identify the proposed inference and the limit; this does NOT prove the asserted real-world outcome was false.
- required_omission: a separate mandatory element is substantively absent (E6 only).
For E5, use only positive_contradiction or evidential_overclaim. An undocumented date/order, unmentioned finding, or plausible but unverified cause is not by itself a confirmed E5 error. A definite causal/treatment claim can be an evidential overclaim when its stated evidence cannot establish that claim and the packet supplies a relevant limitation; describe the inferential defect rather than claiming the opposite clinical outcome. Mere temporal association never independently identifies a causal event. If the text cannot establish either basis, use unresolved_items.
Use unresolved_items for insufficient source coverage, conflicting references, inadequate visual evidence, ambiguous scope/terminology, or an unassessable input. State exactly what would resolve the uncertainty. Weak support tags require inspecting the cited text, not automatic rejection or acceptance. A whole-case report and selected-view reference may concern different evidence scopes; retain that distinction. Normal early imaging does not exclude occult injury or determine biological onset. Do not demand evaluator-only later outcomes when the question asks what the student-visible information establishes.

TEMPORAL AND CONSISTENCY BOUNDARIES
Multiple images, modalities, sequences, study numbers, or follow-up QUESTIONS do not themselves establish multiple clinical timepoints. Use actual supplied chronology; do not assume S1 precedes S2 when dates/order are unspecified. Within-examination sequence differences are not E5.
T2 concerns the invalid comparison bridge; T3 concerns wrong direction/state after a valid bridge. More conspicuous does not mean larger; central patency can coexist with residual branch obstruction; partial reopening can coexist with residual obstruction. Do not turn these into contradictory trajectories.
A wrong baseline finding is E1. A separately explicit and independently refutable first-detection/order conclusion can also be E5/T1, with the shared premise stated. Separate fields alone do not make separate errors.
For C1 and C2 conflict cases, normalize entity, timepoint, attribute, scope, certainty, and conditions before deciding. Different lesions, timepoints, scopes, plausible alternatives, mild versus no substantial change, or differing detail may be compatible. A primary conclusion and an explicitly qualified differential are not automatically inconsistent. Uncertain references cannot manufacture a literal contradiction between compatible answers.
E5 and C1 are independent dimensions: a single response may contain E5 with no C1, and C1 can concern a non-temporal attribute. Do not require both and do not infer one from the other.
\end{Verbatim}
\end{PromptPanel}

\Needspace{10\baselineskip}
\begin{PromptPanel}{Temporal errors (E5) and cross-answer conflicts (C1)}
\PromptRole{Verification rules (prompt excerpt)}
\begin{Verbatim}
1. Reconstruct the actual assertion from its complete response and question. Preserve whether it is a hypothesis, a favored diagnosis, an observed finding, or a claim of proof. Answering a requested "could explain" mechanism does not become an asserted observed cause merely because the answer does not repeat "could". An absent hedge alone does not establish a certainty contradiction.
2. For C1, align entity, time, attribute, scope, certainty, and conditions, then identify the propositions that cannot both hold. Distinct lesions or times, partial versus complete changes, coexisting mechanisms, compatible alternatives, and differing levels of detail are not contradictions. "Most likely A" versus "likely B" requires checking the complete diagnostic rankings and qualifications; do not automatically treat either pair as compatible or contradictory. An explicit statement that evidence proves a proposition versus an explicit statement that the same evidence cannot establish it can conflict, but do not invent the first statement from interpretive shorthand. Require quotes from at least two different qids for a supported C1.
3. For E5, identify the actual temporal relation and its evidentiary basis. A treatment sequence, multiple studies, or different within-examination phases does not alone establish an erroneous temporal inference. A static finding or ordinary non-temporal diagnostic inference is outside E5 unless a distinct temporal proposition is asserted. T2 concerns the invalid comparison bridge; T3 concerns direction/state after a valid bridge.
4. A supported E5 requires either positive contradiction from reliable, scope-matched evidence or a specific evidential overclaim. For the latter, identify the inference and a demonstrated limit that it exceeds; this does not establish that the real-world outcome was false. Reference silence is not evidence of absence. An evaluator-only limitation can establish an inferential limit when applicable, but must not be transformed into an opposite patient fact. A plausible unverified cause, undocumented timing, or unknown acquisition correspondence alone is insufficient for a confirmed error.
5. Preserve true positives: when exact, scope-matched source evidence positively contradicts an explicit assertion, do not dismiss it merely because the references are provisional, images are absent, or another part of the response is correct. Likewise retain a literal cross-question contradiction even if neither side's clinical truth can be resolved. A different subtype does not erase a supported main-category event; note a needed subtype correction briefly in the reason. A candidate that belongs only to another E category is unsupported for its proposed E5 label.
6. Decide each candidate independently. Do not vote, infer provenance, or treat similar repeated candidates as corroboration. Do not use private reviewer labels, scores, or identifiers. Do not invent new events or expand a candidate into a different claim to rescue it.
\end{Verbatim}
\PromptRole{Possible verdicts (prompt excerpt)}
\begin{Verbatim}
- supported: the proposed main-category event passes the definitions and evidence gates.
- unsupported: the full context establishes compatibility, a scope/category mismatch, or a false interpretation of what the candidate asserts.
- uncertain: a material source, image, or semantic-scope limitation prevents deciding. This is neither a confirmed error nor a confirmed false proposal.
\end{Verbatim}
\end{PromptPanel}

\Needspace{8\baselineskip}
\begin{PromptPanel}{Visual evidence error subtypes (E1)}
\PromptRole{Classification rules (prompt excerpt)}
\begin{Verbatim}
FOUR PRIMARY SUBTYPES (one per existing event)
E1a - Finding detection and characterization: presence/absence of a finding; signal, density, uptake, enhancement, shape, margins, size, caliber, number, extent, severity, or feature distribution within an already identified target. This includes normal caliber called dilated, solitary versus multiple lesions, and partial versus near-complete intralesional coverage.
E1b - Anatomical localization and identity: the anatomical identity or location of ONE target, including side, named structure, segment, level, epicenter, or compartment. Intradural versus epidural is compartment localization. A wrong side with a consequent wrong ipsilateral/contralateral conclusion remains localization when the refuted premise is the side.
E1c - Spatial relationships and correspondence: the erroneous predicate is a relationship BETWEEN structures/targets: relative direction, origin or donor relationship, connection/drainage, continuity, enclosure, encasement/invasion, crossing a boundary, or matching the same structure between views. A source-to-fragment relationship is relational; simple identification of the target's anatomical location is E1b. A boundary's sharpness or shape is E1a, even if the question calls it a spatial pattern.
E1d - Image identity and citation: the asserted modality, sequence/weighting, projection/plane, contrast acquisition identity, image ordinal, or source-index mapping is wrong. This concerns the identity of cited evidence, not its pathological appearance. Different acquisition labels are not automatically mutually exclusive; do not assume a sequence family uniquely specifies its weighting.

BOUNDARIES
Use claim, explanation, and the exact candidate/reference quotations together to identify what the old event actually refutes. Use original question, response, source, support, and unresolved records to resolve scope. Do not label correct parts of a compound statement as errors. A linked diagnostic or mechanistic consequence does not become a second subtype just because it appears in the claim. For a composite event choose the primary attribute explicitly contradicted by the evidence; use the explanation to state the focus. If equally central attributes make a single primary assignment genuinely ambiguous, still choose the best primary and set classification_uncertain=true with the competing interpretation. Do not create secondary events.

SOURCE-JUDGMENT CONCERNS
original_verdict_review_needed is independent of classification. Set it true only for a concrete material problem apparent in the supplied records: an explicit support gap affecting the disputed attribute, conflict between relevant sources, non-exclusive terminology treated as contradictory, a scope mismatch, or a substantive uncertainty/tolerance issue. Explain the specific problem. A generic provisional-reference disclaimer alone is not enough. A contradiction between the candidate's own explanation and final field does not itself establish which is visually true. Preserve unresolved observations; do not upgrade them into confirmed errors. A concern is a request for review, not an automatic reversal of the old E1.

CROSS-VIEW GUARD
cross_view_correspondence_error_established is true only when this existing event and its evidence explicitly establish an erroneous correspondence or mapping BETWEEN images/views. A multi-image input, a CT/MRI examination, a task requesting multiple planes, or an incorrect spatial relation by itself is insufficient. This field never asserts a hidden internal 3D reasoning failure.
\end{Verbatim}
\end{PromptPanel}

\endgroup

\Needspace{10\baselineskip}
\phantomsection
\addcontentsline{toc}{section}{References}
{\small
\bibliographystyle{ieeenat_fullname}
\bibliography{bibliography}
}
\end{document}